%% file: main.tex
\documentclass{article}
\usepackage[T1]{fontenc}
\usepackage{valenteam}
\usepackage{microtype}
\usepackage{amsmath,amsthm}
\usepackage{hyperref}
\usepackage{xspace}
\input{preamble}
\usepackage{tikz}
\usetikzlibrary{arrows.meta,positioning,fit,calc,backgrounds,shapes.misc,decorations.pathreplacing}

\theoremstyle{definition}

\theoremstyle{remark}

\let\ours\relax
\let\up\relax
\let\down\relax
\input{macros}

\AddToHook{env/table/begin}{\setlength{\extrarowheight}{2.3pt}}

\newcommand{\VTlogo}[1][1.05em]{\includegraphics[height=#1]{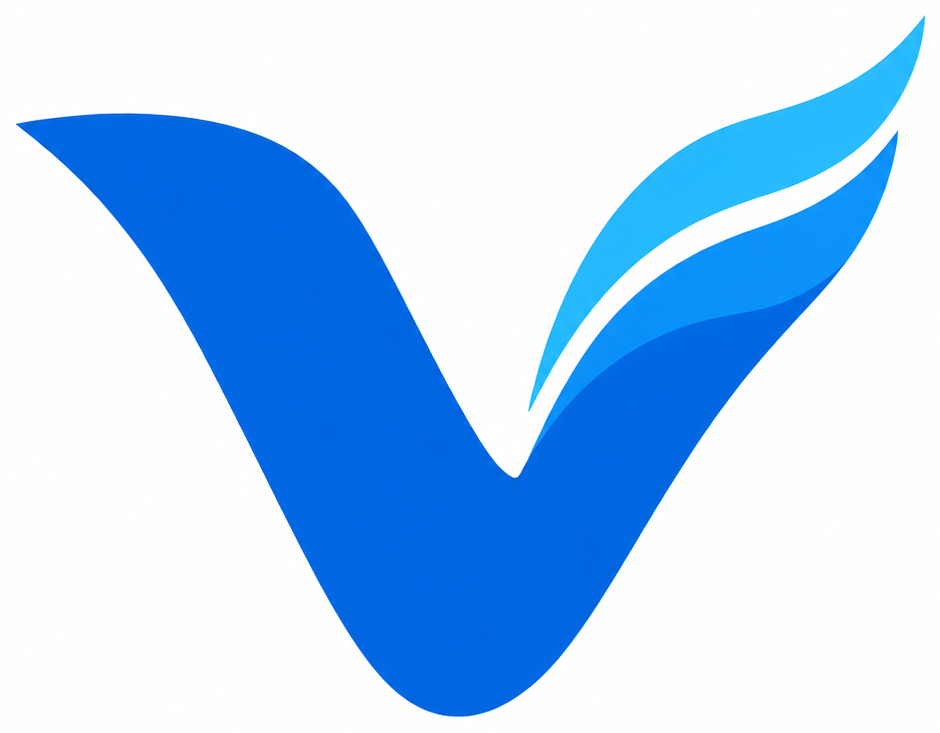}}
\runningtitle{Valen-Decision-1.5 Technical Report}
\weblink{https://valen-team.github.io/}
\ghlink{https://github.com/Valen-Team/Valen}
\hflink{https://huggingface.co/Valen-Team}
\title{Valen-Decision-1.5 Technical Report}
\affiliations{Shanghai Jiao Tong University, Fudan University}
\hypersetup{
    colorlinks=true, citecolor=vtdeepblue, linkcolor=vtdeepblue, urlcolor=vtdeepblue,
    pdftitle={Valen-Decision-1.5 Technical Report},
    pdfauthor={Valen Team},
    pdfkeywords={decision models, System One, vision-language models, scaling, calibration, visual grounding}
}

\begin{document}
\valenfrontmatter{%
\begin{abstract}
\fontsize{10.5}{12.8}\selectfont
\setlength{\parskip}{5pt}
\vtwo{} is an open family of five fast, non-deliberative (System One) multimodal decision models (0.8B--27B). Given text, images, or video, the models return probabilities for predicates, choices, and ordinal scores in one forward pass without decoding text. We adapt the block-bidirectional attention used in Base Labs' Mammoth-1 and Elephant-1 to process multiple questions over a shared state. In the same pass, an anchor-free head uses the visual grid to locate each referent without requiring candidate boxes.

Across ten public tracks, mean negative log-likelihood and Brier score fall monotonically with model size. The 27B model leads five 27B-class peers on eight of nine shared tracks, scoring 82.8 on Decision Index Vision and 74.6 on Text. Its mean Brier score is 32--41\% lower across seven tracks.

On BANKING77, a fixed validation threshold lets the 4B model route 76.1\% of held-out tickets with 1.85\% error among accepted cases. On 13 images, the 27B model localizes 27 of 30 referents at an intersection-over-union threshold of 0.75, yet assigns high confidence to all three misses. A paired 0.8B ablation also shows that bidirectional attention can hurt accuracy when dozens of questions share one state. We release all five models and JevalKit under Apache~2.0.
\end{abstract}
}

\begin{figure}[h!]
\centering
\includegraphics[width=\textwidth]{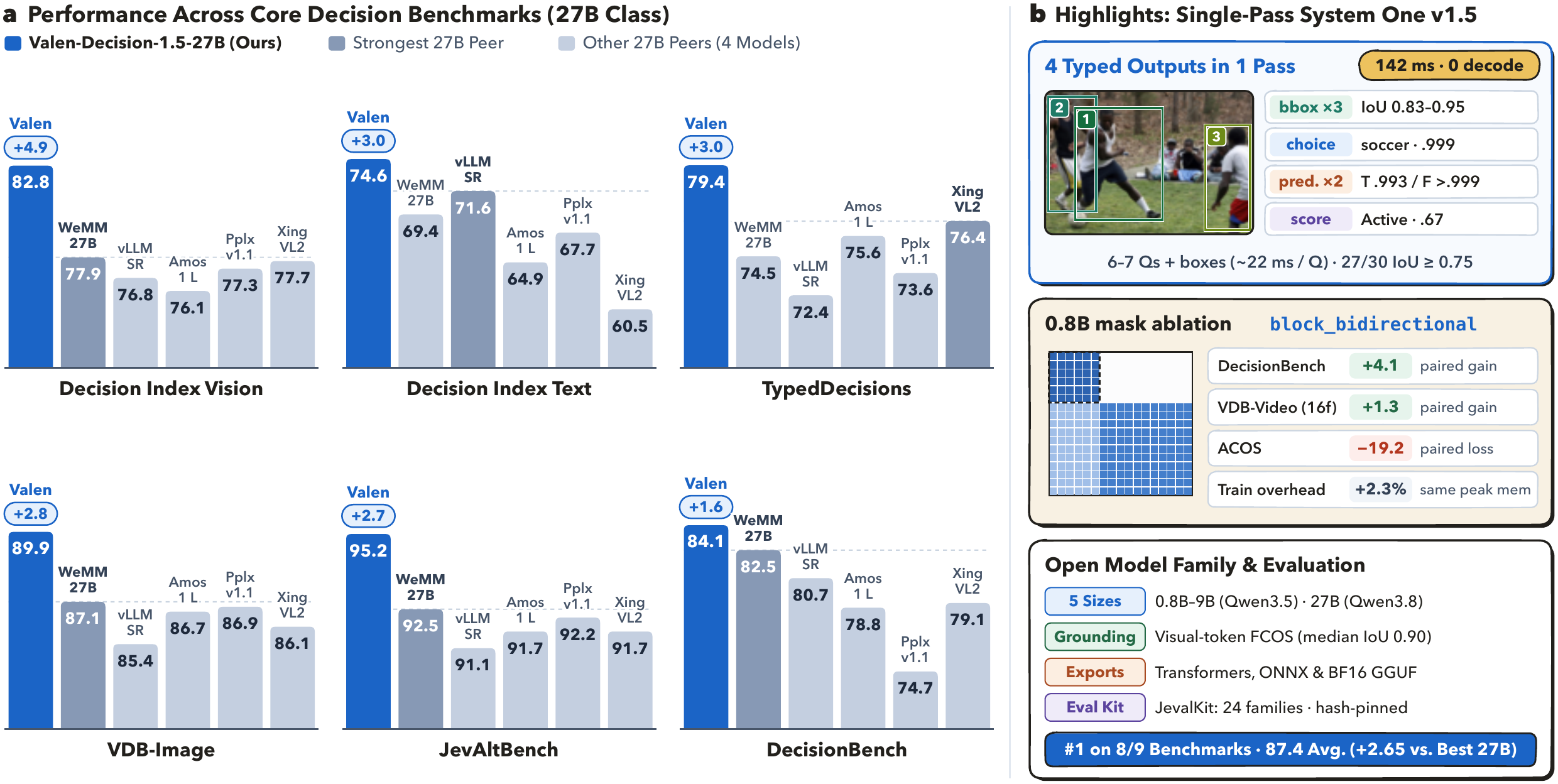}
\caption{\textbf{Performance and design.} (a) Public Decision Index scores and accuracies (\%) for six 27B-class models (\cref{tab:main}). Each chart uses its own vertical scale. The label above the blue bar gives the margin over the strongest peer on that track. (b) A mixed request, the 0.8B ablation of the two-block mask \citep{kirkby2026mammoth}, and released checkpoints. The 142\,ms mean covers 13 requests with six or seven questions each.}
\label{fig:teaser}
\end{figure}
\clearpage

\input{sections/1_introduction}
\input{sections/2_scope}

\input{sections/3_architecture}
\input{sections/4_scaling}

\input{sections/5_capabilities}
\input{sections/6_analysis}
\input{sections/7_limitations}
\input{sections/8_conclusion}

{
    \fontsize{9}{11}\selectfont
    \raggedright
    \setlength{\bibsep}{3.8pt plus 0.5pt minus 0.5pt}
    \bibliography{refs}
    \bibliographystyle{valenteam}
}

\clearpage
\appendix
\input{sections/contributors}
\input{sections/app_evaluation}
\input{sections/app_decontamination}
\clearpage
\input{sections/app_slices}
\input{sections/app_cases}
\input{sections/app_system_card}
\FloatBarrier
\input{sections/app_related}

\end{document}

%% file: preamble.tex
\usepackage{textcomp}
\makeatletter
\DeclareFontFamily{OMS}{zi4}{}
\DeclareFontShape{OMS}{zi4}{m}{n}{<->ssub*cmsy/m/n}{}
\DeclareFontShape{OMS}{zi4}{b}{n}{<->ssub*cmsy/b/n}{}
\DeclareFontShape{OMS}{zi4}{bx}{n}{<->ssub*cmsy/b/n}{}
\makeatother

\usepackage{amsmath, amssymb, mathtools, nicefrac}
\usepackage{booktabs, multirow, array, makecell, adjustbox, colortbl, tabularx}
\usepackage{graphicx, subcaption, float, wrapfig, placeins}
\usepackage{pifont}
\usepackage{caption}
\usepackage{listings}
\usepackage[capitalize]{cleveref}

\definecolor{vtgreen}{HTML}{1B9E5A}
\definecolor{vtgood}{HTML}{0B7A3B}
\definecolor{vtbad}{HTML}{B3261E}
\definecolor{vtwarn}{HTML}{B45309}
\definecolor{vtbggray}{HTML}{F4F6FA}
\definecolor{vthead}{HTML}{E3EEF9}

\newcommand{\up}[1]{\textsubscript{\textcolor{vtgood}{+#1}}}
\newcommand{\down}[1]{\textsubscript{\textcolor{vtbad}{--#1}}}
\newcommand{\dpos}[1]{\textcolor{vtgood}{\textbf{+#1}}}
\newcommand{\dneg}[1]{\textcolor{vtbad}{\textbf{#1}}}
\newcommand{\dmut}[1]{\textcolor{vtgray}{#1}}
\newcommand{\tagblue}[1]{{\scriptsize\textcolor{vtdeepblue}{\textbf{#1}}}}
\newcommand{\taggreen}[1]{{\scriptsize\textcolor{vtgood}{\textbf{#1}}}}
\newcommand{\tagorange}[1]{{\scriptsize\textcolor{vtwarn}{\textbf{#1}}}}
\newcommand{\taggray}[1]{{\scriptsize\textcolor{vtgray}{#1}}}

\newcommand{\tablestyle}[2]{\setlength{\tabcolsep}{#1}\renewcommand{\arraystretch}{#2}\centering\footnotesize}
\newcommand{\ours}{\rowcolor{vtpaleblue}}

\lstdefinestyle{vtcode}{
    basicstyle=\ttfamily\fontsize{8pt}{9.5pt}\selectfont,
    keywordstyle=\color{vtdeepblue}\bfseries,
    commentstyle=\color{vtgray},
    stringstyle=\color{vtgreen},
    backgroundcolor=\color{vtpaleblue},
    frame=none,
    breaklines=true,
    breakatwhitespace=true,
    breakindent=0pt,
    columns=fullflexible,
    keepspaces=true,
    showstringspaces=false,
    escapeinside={(*@}{@*)},
    numbers=none,
    xleftmargin=5pt,
    xrightmargin=5pt,
}
\newtcolorbox{VTbox}[2][]{
    enhanced, breakable,
    colback=white,
    colframe=vtblue,
    colbacktitle=vtblue,
    coltitle=white,
    fonttitle=\bfseries\small,
    boxrule=0.8pt,
    arc=2pt,
    left=6pt, right=6pt, top=5pt, bottom=5pt,
    title=#2, #1
}
\newtcolorbox{VTnote}[1][]{
    enhanced, breakable,
    colback=vtpaleblue,
    colframe=vtpaleblue,
    borderline west={2.5pt}{0pt}{vtblue},
    boxrule=0pt,
    arc=0pt,
    left=8pt, right=6pt, top=4pt, bottom=4pt,
    #1
}

%% file: macros.tex
\newcommand{\vone}{Valen-Decision-1.0}
\newcommand{\vtwo}{Valen-Decision-1.5}
\newcommand{\code}[1]{\texttt{\small #1}}
\newcommand{\qtype}[1]{\textsf{#1}}            % question types: predicate, choice, score, bbox
\newcommand{\mask}[1]{\texttt{\small #1}}      % attention-mask names

\newcommand{\ours}{\rowcolor{vtpaleblue}}
\newcommand{\up}{$\uparrow$}
\newcommand{\down}{$\downarrow$}
\newcommand{\best}[1]{\textcolor{vtdeepblue}{\textbf{#1}}}
\newcommand{\second}[1]{\underline{#1}}
\newcommand{\cov}[1]{\rlap{\textsuperscript{#1}}}     % coverage footnote letter inside a cell
\newcommand{\state}{s}

\newcommand{\Cset}{\mathcal{C}}
\newcommand{\Qset}{\mathcal{Q}}
\newcommand{\R}{\mathbb{R}}
\DeclareMathOperator*{\argmax}{arg\,max}
\DeclareMathOperator{\softmax}{softmax}
\DeclareMathOperator{\GIoU}{GIoU}

\definecolor{vblue}{HTML}{2A78D6}
\definecolor{vorange}{HTML}{EB6834}
\definecolor{vaqua}{HTML}{1BAF7A}
\definecolor{vviolet}{HTML}{8B5CC9}
\definecolor{vink}{HTML}{52514E}
\definecolor{vmuted}{HTML}{8A8984}
\definecolor{vlight}{HTML}{EEF3FB}

%% file: sections/1_introduction.tex
\section{Introduction}
\label{sec:intro}

A customer asks to change a delivery address. Given a choice of tracking, refunds, and billing, our 0.8B model assigns 99.1\% probability to tracking (\cref{app:cases}). A system that routes every ticket above a 99\% threshold would accept this error. Routing requires two judgments about the same message. Does any available queue cover the request? If so, which one fits best? A visual agent faces a similar problem when it must locate a button on a screen and decide whether to click it.

Generative vision-language models \citep{liu2023visual,bai2025qwen25vl} can answer both kinds of questions in natural language. Decoding adds latency, and judgments can vary with candidate order \citep{zheng2023judging,wang2024large,pezeshkpour2024large} and fine visual detail \citep{li2025vlrewardbench,chen2024mllm}. Automating a decision also requires reliable uncertainty estimates \citep{openai2023gpt4,tian2023just,xiong2024can}. Specialized rerankers \citep{zhang2025qwen3} and safety classifiers \citep{inan2023llama,zeng2025shieldgemma} score inputs directly, typically for a fixed task. System One decision models \citep{typesafe2026jev} let callers specify the questions and candidates at inference time and return probabilities without decoding text.

\vone{} \citep{valen2026repo} applied this approach to text, images, and video by encoding the input state and all questions in a single sequence. Consider seven questions about a $640\times480$ image. Processing them independently without caching requires 2,100 visual tokens. A shared request uses 300 (\cref{sec:formulation}). Causal attention prevented early video tokens from attending to later frames. Each question could read earlier questions but had no access to later ones. Callers had to supply candidate boxes for localization.

\textbf{\vtwo{}} supports decisions and visual grounding in the same forward pass (\cref{fig:teaser}). We adapt block-bidirectional attention from Base Labs' Mammoth-1 and \mbox{Elephant-1} \citep[Sec.~2.3]{kirkby2026mammoth}. In full-attention layers, each state token can attend to the entire state while remaining independent of the questions. This allows callers to reuse the cached state when the questions change. The recurrent layers remain causal. Base Labs uses a separate suffix for each question. We pack multiple questions into one suffix (\cref{sec:attention}).

Sharing the state leaves a second design choice open. Should each question have access to the others? In \cref{fig:masks}c, every question can attend to the instructions and candidates of all other questions. In panel~(d), each question can attend only to the shared state, the delimiters, and its own tokens. Both masks encode the image once. They differ in what the questions can exchange through full attention.

Two output heads read the resulting representations (\cref{fig:arch}). One returns probabilities for predicates, choices, and ordinal ratings. The other uses an anchor-free detector based on FCOS \citep{tian2019fcos} to locate a described object directly on the visual grid. A caller can thus ask which sport a photograph depicts, whether someone is kicking a ball, and where that player is, all in one request (\cref{app:cases}).

We evaluate five model sizes from 0.8B to 27B on ten public tracks. Mean negative log-likelihood and Brier score improve at every step in size (\cref{sec:scaling}). The 27B model leads five peers on eight of nine shared tracks (\cref{sec:main-results}). On BANKING77 \citep{casanueva2020efficient}, tightening the validation error target from 5\% to 2\% reduces the number of tickets the 4B model routes automatically from 971 to 654 out of 1,276. Errors among those tickets fall from 18 to three (\cref{sec:calibration}).

In a paired 0.8B experiment, switching from causal to block-bidirectional attention improves video accuracy by 1.32 points but reduces accuracy by 19.21 points on ACOS, an aspect-level sentiment task with about 58 questions per state. The experiment changes attention within both the state and the questions, so it cannot isolate their individual effects. It tests a simpler mask than the released \mask{bbox\_blocks} policy (\cref{sec:ablation-mask}).

In the grounding study, the 27B model assigns each of two descriptions to the wrong cat, with confidence scores of 0.84 and 0.94 (\cref{sec:cases}). These scores measure the probability mass inside each box. The caller must still check which cat the box encloses, just as the routing system must check whether any queue can handle the request.

%% file: sections/2_scope.tex
\section{Scope and Open Release}
\label{sec:scope}

\Cref{tab:configs} links the five Apache~2.0 checkpoints, in Transformers and ONNX formats, plus BF16 GGUF packages for Valen-enabled \code{llama.cpp}. Each configuration specifies the trained \mask{bbox\_blocks} mask. We also release JevalKit \citep{jevalkit2026}, frozen benchmark views, and VisualDecisionBench (VDB) \citep{vdb2026}. We report training counts and overlap checks (\cref{app:decontamination}) but cannot redistribute all third-party data.

We use only the public Decision Index (DI) Vision~0.4 and Text~0.4.1 tracks \citep{decisionindex2026}. The 27B comparison uses the November~6, 2026 board (\cref{tab:main}). Scaling, calibration, video, latency, and slice results use the November~10 JevalKit snapshot (\code{c61a32ee}). Harness updates account for differences of 0.01--0.21 points between snapshots. The grounding study tests mixed requests on 30 curated expressions across 13 images (\cref{sec:grounding-results}). Full-split localization remains open.

\input{tables/configs}

%% file: tables/configs.tex
% Model configurations and open Hugging Face checkpoints.
% REAL: backbone names (CHANGELOG 0.4.0); layer splits, head sizes and max length read from released
% checkpoint configs; Params from safetensors metadata of huggingface.co/Valen-Team/Valen-Decision-1.5-*.
\begin{table}[H]
\caption{\textbf{Open checkpoints.} The layer counts list DeltaNet first and full attention second. Parameters include vision, backbone, and both heads. Links lead to each export.}
\label{tab:configs}
\vskip 0.06in
\tablestyle{4.2pt}{1.24}
\begin{tabularx}{\textwidth}{l >{\raggedright\arraybackslash}X c c c c}
\toprule
\rowcolor{vthead}
\textbf{Model} & \textbf{Backbone} & \textbf{Layers} & \textbf{Params} & \textbf{Max Length} & \textbf{Hugging Face Exports} \\
\midrule
0.8B & Qwen3.5-0.8B & 18 / 6  & 857M  & 16K & \href{https://huggingface.co/Valen-Team/Valen-Decision-1.5-0.8B}{Weights} \textperiodcentered\ \href{https://huggingface.co/Valen-Team/Valen-Decision-1.5-0.8B-ONNX}{ONNX} \textperiodcentered\ \href{https://huggingface.co/Valen-Team/Valen-Decision-1.5-0.8B-GGUF}{GGUF} \\
2B   & Qwen3.5-2B   & 18 / 6  & 2.22B & 16K & \href{https://huggingface.co/Valen-Team/Valen-Decision-1.5-2B}{Weights} \textperiodcentered\ \href{https://huggingface.co/Valen-Team/Valen-Decision-1.5-2B-ONNX}{ONNX} \textperiodcentered\ \href{https://huggingface.co/Valen-Team/Valen-Decision-1.5-2B-GGUF}{GGUF} \\
4B   & Qwen3.5-4B   & 24 / 8  & 4.55B & 16K & \href{https://huggingface.co/Valen-Team/Valen-Decision-1.5-4B}{Weights} \textperiodcentered\ \href{https://huggingface.co/Valen-Team/Valen-Decision-1.5-4B-ONNX}{ONNX} \textperiodcentered\ \href{https://huggingface.co/Valen-Team/Valen-Decision-1.5-4B-GGUF}{GGUF} \\
9B   & Qwen3.5-9B   & 24 / 8  & 8.40B & 16K & \href{https://huggingface.co/Valen-Team/Valen-Decision-1.5-9B}{Weights} \textperiodcentered\ \href{https://huggingface.co/Valen-Team/Valen-Decision-1.5-9B-ONNX}{ONNX} \textperiodcentered\ \href{https://huggingface.co/Valen-Team/Valen-Decision-1.5-9B-GGUF}{GGUF} \\
\ours
\textbf{27B} & \textbf{Qwen3.8-27B} & \textbf{48 / 16} & \textbf{26.1B} & \textbf{16K} & \href{https://huggingface.co/Valen-Team/Valen-Decision-1.5-27B}{\textbf{Weights}} \textperiodcentered\ \href{https://huggingface.co/Valen-Team/Valen-Decision-1.5-27B-ONNX}{\textbf{ONNX}} \textperiodcentered\ \href{https://huggingface.co/Valen-Team/Valen-Decision-1.5-27B-GGUF}{\textbf{GGUF}} \\
\midrule
\rowcolor{vtbggray}
\multicolumn{6}{l}{\textbf{Ecosystem:} \href{https://huggingface.co/datasets/Valen-Team/VisualDecisionBench}{VisualDecisionBench} \textperiodcentered\ \href{https://github.com/Valen-Team/JevalKit}{JevalKit} \textperiodcentered\ \href{https://huggingface.co/spaces/Valen-Team/JevalKit-Leaderboard}{Leaderboard} \textperiodcentered\ \href{https://huggingface.co/spaces/Valen-Team/Valen-API}{Playground} \textperiodcentered\ \href{https://github.com/Valen-Team/valen-sdk-python}{Python}/\href{https://github.com/Valen-Team/valen-sdk-js}{JS}/\href{https://github.com/Valen-Team/valen-sdk-cpp}{C++} clients} \\
\bottomrule
\end{tabularx}
\end{table}

%% file: sections/3_architecture.tex
\section{Architecture and Training}
\label{sec:architecture}

\vtwo{} retains the \vone{} request and loading interfaces. The v1.0 configuration uses causal attention and omits the grounding head.

\begin{figure}[!b]
\centering
\includegraphics[width=\textwidth]{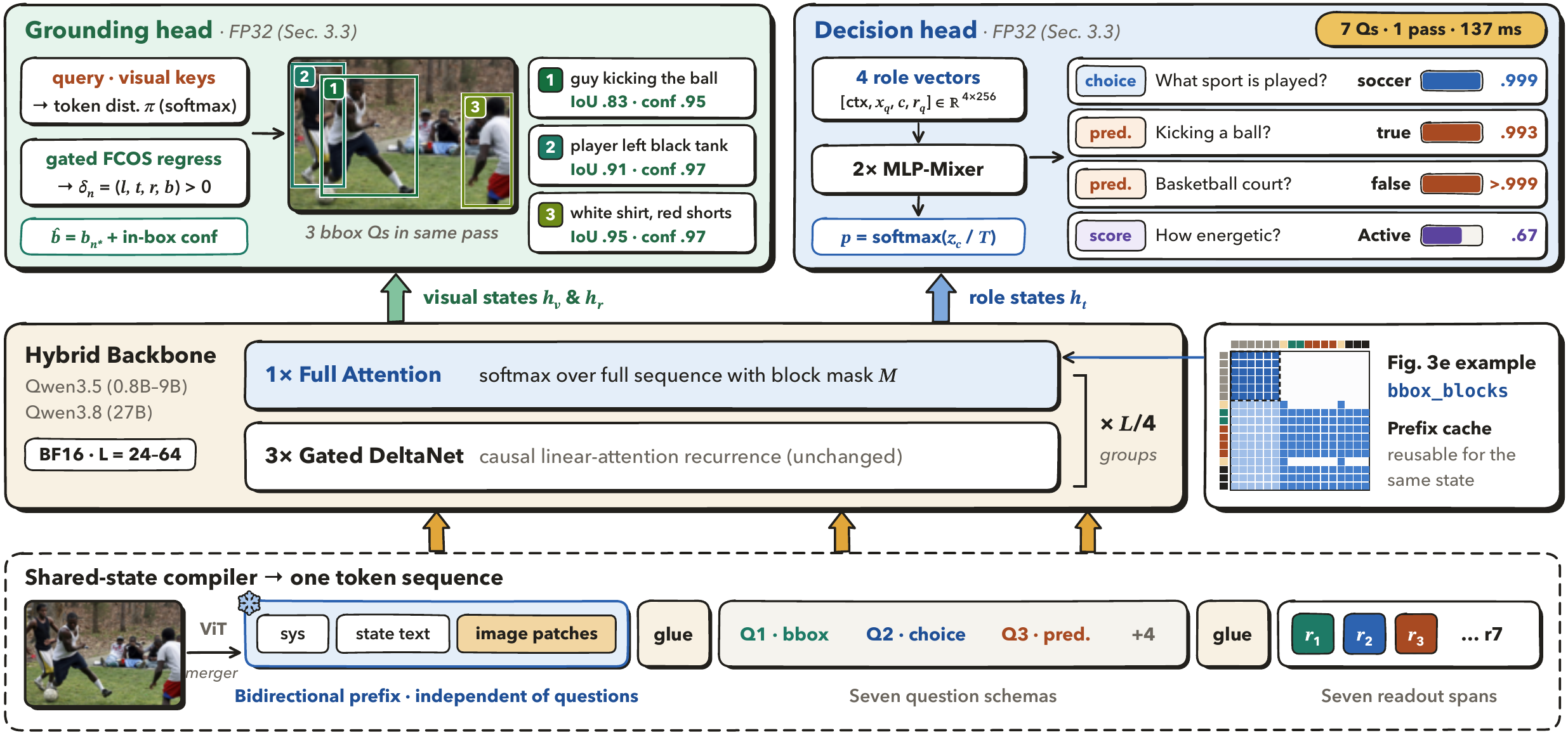}
\caption{\textbf{One pass through \vtwo{}-27B.} Read from bottom to top. The compiler, hybrid backbone, and two FP32 heads process seven questions about one image in 137\,ms.}
\label{fig:arch}
\end{figure}

\subsection{Typed Questions and Shared State}
\label{sec:formulation}

Requests pair a state $\state$ of interleaved text, images, or 16-frame clips with ordered questions $\Qset=(q_1,\dots,q_n)$. Questions specify an instruction, type, and optional candidate descriptions. A \qtype{predicate} (\code{noul} in JevalKit) returns $p(\text{true})$. A \qtype{choice} returns the distribution over caller-supplied candidates $\Cset_q$ and its argmax. A \qtype{score} returns probabilities over $K$ ordered levels and their expected index $\hat y=\sum_{k=0}^{K-1}k\,p_k$. A \qtype{bbox} returns a normalized box and confidence for a referring expression.

Both endpoints compile one sequence (\cref{fig:arch}). All question schemas $q_i$ precede the readout spans $r_i$.
\begin{equation*}
[\,\text{system}\mid \state \mid g_1\mid q_1\mid\dots\mid q_n\mid g_2\mid r_1\mid\dots\mid r_n\,].
\end{equation*}
The compiler assigns segment ID $\sigma=-1$ to the prefix, $0$ to the shared delimiters $g_1,g_2$, $i$ to both $q_i$ and $r_i$, and $-2$ to padding. Encoding the state once saves $(n-1)|\state|$ tokens. A $640\times480$ photo contributes 300 visual tokens.

\subsection{Hybrid Backbone and Block Attention}
\label{sec:attention}

Qwen3.5 (0.8B--9B) and Qwen3.8 (27B) \citep{qwen35,qwen38} interleave three causal Gated DeltaNet layers \citep{yang2025gated} with one full-attention layer. Following \citet[Sec.~2.3]{kirkby2026mammoth}, we change only full attention. Base Labs uses a separate suffix per question. We pack all questions into one suffix over the same bidirectional prefix. For non-padding query $i$ and key $j$, the four noncausal variants use
\begin{equation}
\label{eq:mask}
M_{ij}=
\begin{cases}
\mathbf{1}[\sigma_j=-1] & \sigma_i=-1,\\
1 & \sigma_i\ge 0,\ \sigma_j=-1,\\
B_m(i,j) & \sigma_i\ge 0,\ \sigma_j\ge 0.
\end{cases}
\end{equation}
The causal baseline allows keys $j\le i$ at every position. The \mask{prefix\_lm} mask keeps this constraint in the suffix. With \mask{block\_bidirectional}, all suffix pairs are visible. The two remaining masks use \mbox{$B_m(i,j)=\mathbf{1}[b_j\in\{0,b_i\}]$}, where $b$ denotes the effective block ID. For \mask{question\_blocks}, $b=\sigma$.

\begin{figure}[tbp]
\centering
\includegraphics[width=\textwidth]{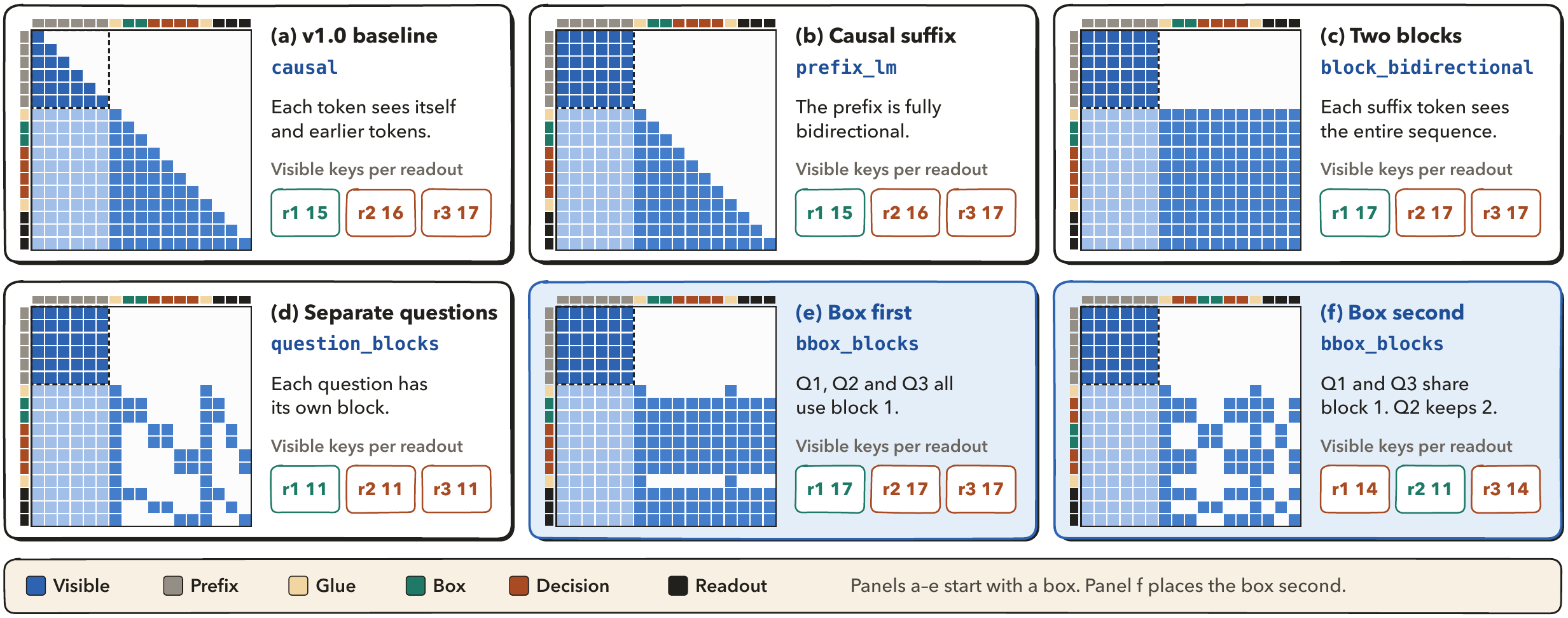}
\caption{\textbf{Full-attention visibility in \href{https://github.com/Valen-Team/Valen/blob/v0.4.0/valen/modeling/qwen/block_attention.py}{Valen v0.4.0}.} Rows are queries, columns are keys. The example uses six prefix tokens, two delimiters, three two-token schemas and three readouts. Panel (c) follows \citet{kirkby2026mammoth}. Panels (e) and (f) swap the box and choice questions.}
\label{fig:masks}
\end{figure}

In \mask{bbox\_blocks}, non-box questions take ID~1. Boxes keep their question IDs. A first-position box thus shares block~1 with decisions (\cref{fig:masks,tab:compile-spans}).

Causal recurrences can carry information between questions, so direct mask visibility does not imply order invariance. No layer sends suffix information into the prefix. We measured zero prefix drift under suffix changes (\cref{app:system-card}), permitting cache reuse for identical prefixes \citep{kwon2023efficient,zheng2024sglang}.

\subsection{Decision and Grounding Heads}
\label{sec:decision-head}
\label{sec:grounding}

\begin{figure}[H]
\centering
\includegraphics[width=\textwidth]{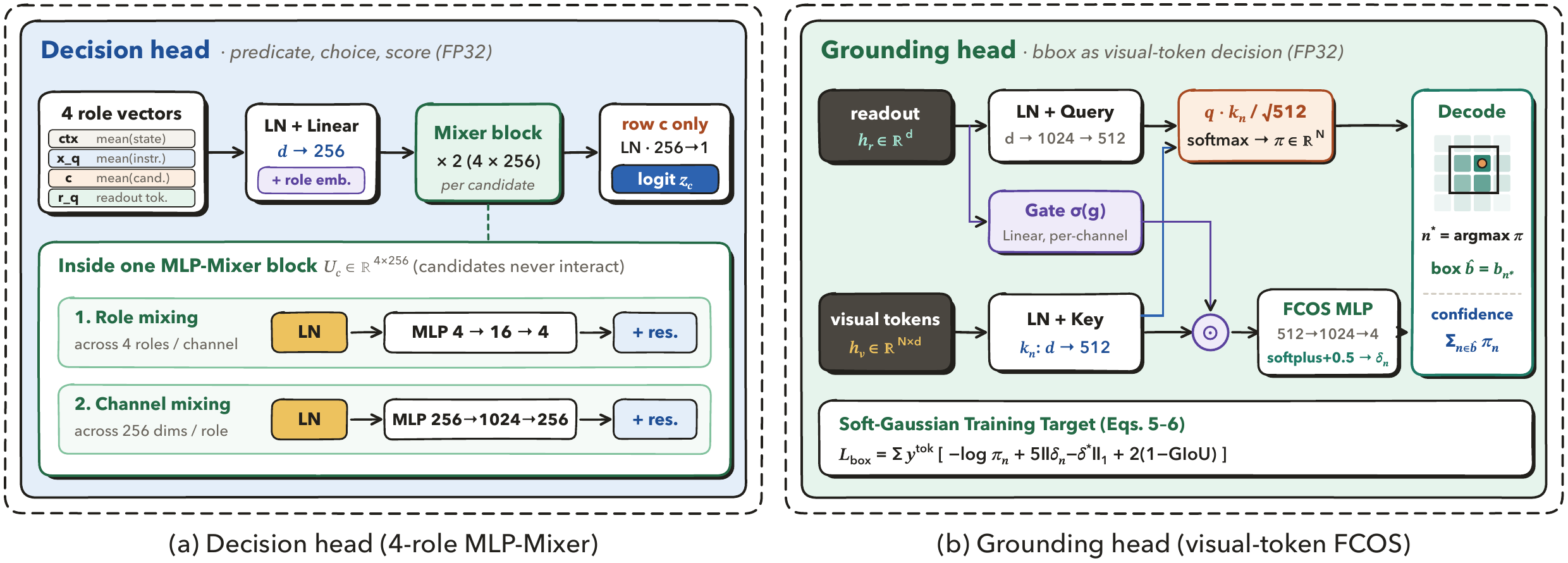}
\caption{\textbf{FP32 heads.} (a) Learned role embeddings distinguish the four inputs. (b) The readout scores visual keys and gates the edge regressor.}
\label{fig:heads}
\end{figure}

Both heads read BF16 states $h_t$ in FP32 (\cref{fig:heads}). The decision head projects context, instruction, and candidate means plus the readout into four vectors per candidate $c$.
\begin{equation}
\label{eq:roles}
U_c=\bigl[\,\bar h_{\text{ctx}},\ \bar h_{x_q},\ \bar h_{c},\ h_{r_q}\,\bigr]\,W\in\R^{4\times 256}.
\end{equation}
Two MLP-Mixer blocks \citep{tolstikhin2021mlp} mix roles ($4\to16\to4$) and channels ($256\to1024\to256$). The candidate row yields logit $z_c$ and $p(c\mid\state,q)=\softmax_c(z_c/T)$ with default $T=1$. Candidates share weights and run independently inside the head.

\begin{figure}[tb]
\centering
\includegraphics[width=\textwidth]{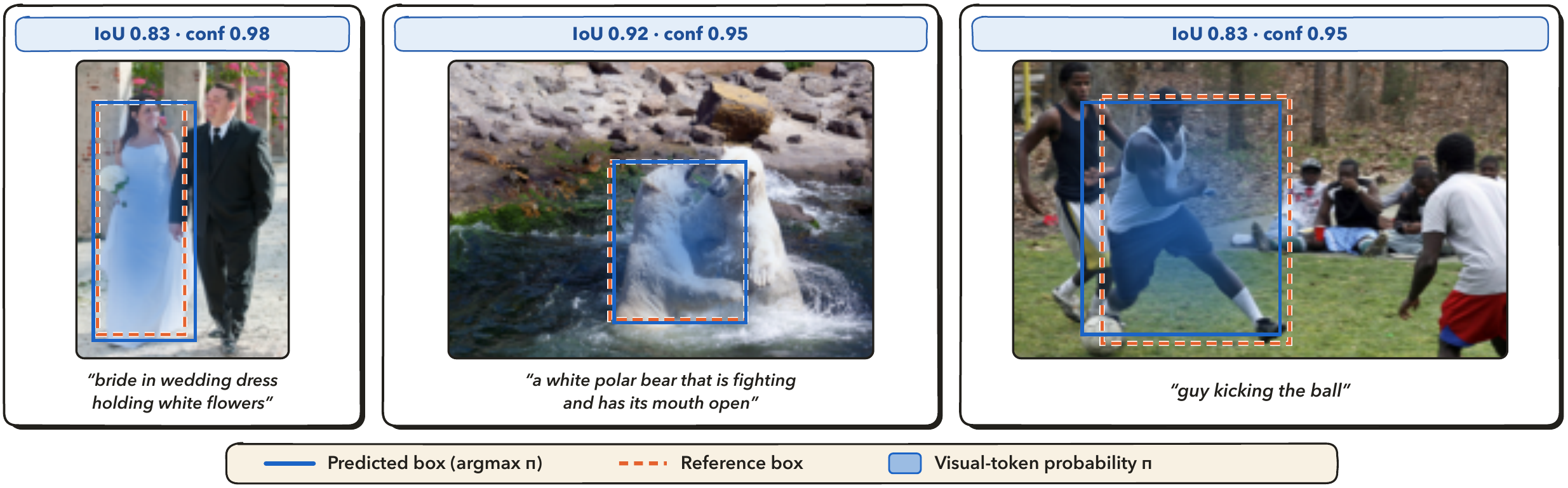}
\caption{\textbf{Grounding on COCO \citep{lin2014microsoft}.} Shading shows $\pi$. Solid blue boxes are 27B predictions and dashed orange boxes are references.}
\label{fig:grounding}
\end{figure}

For grounding, a two-layer head (width 512, hidden size 1024) scores each visual token $v_n$ in the referenced image and predicts FCOS edge distances $\delta_n=(l,t,r,b)$ \citep{tian2019fcos}.
\begin{equation}
\label{eq:ground}
z_n=f_\theta(h_{r_q},h_{v_n}),\qquad \pi=\softmax_n(z_n),\qquad \delta_n=g_\theta(h_{r_q},h_{v_n})\in\R_{+}^{4}.
\end{equation}
\begin{samepage}
At grid center $(x_n,y_n)$, the proposal is $b_n=(x_n-l,y_n-t,x_n+r,y_n+b)$ in normalized original-image coordinates. Softplus with a half-cell floor ensures a minimum extent of one cell.\par
\end{samepage}
We select the most probable token's box and sum the mass of all token centers inside it.
\begin{equation}
\label{eq:conf}
\hat b=b_{n^\ast},\quad n^\ast=\argmax_n\pi_n,\quad
\text{conf}(\hat b)=\!\!\sum_{n:\,(x_n,y_n)\in\hat b}\!\!\pi_n .
\end{equation}
This gives large objects credit for probability distributed over many cells (\cref{fig:grounding}).

The target for box $b^\ast$ is a truncated Gaussian centered at $(m_x,m_y)$. Each standard deviation is one quarter of the corresponding side length, floored at half a grid cell. If no center lies inside, we assign all mass to the nearest cell. Otherwise,
\begin{equation}
\label{eq:toktarget}
y^\text{tok}_n \;\propto\;
\exp\!\Bigl(-\tfrac12\Bigl[\bigl(\tfrac{x_n-m_x}{s_x}\bigr)^{2}+\bigl(\tfrac{y_n-m_y}{s_y}\bigr)^{2}\Bigr]\Bigr)\cdot\mathbf{1}\bigl[(x_n,y_n)\in b^\ast\bigr].
\end{equation}
These weights combine token cross-entropy with L1 and generalized IoU regression \citep{carion2020end,rezatofighi2019generalized}, using $\lambda_1=5$ and $\lambda_\text{GIoU}=2$.
\begin{equation}
\label{eq:boxloss}
\mathcal{L}_\text{box}=\sum_{n=1}^{N} y^\text{tok}_n\Bigl[-\log\pi_n+\lambda_1\lVert\delta_n-\delta^\ast\rVert_1+\lambda_\text{GIoU}\bigl(1-\GIoU(b_n,b^\ast)\bigr)\Bigr].
\end{equation}

\subsection{Data and Training}
\label{sec:data}
\label{sec:training}

We extend the \vone{} corpus with typed text and vision tasks and mixed grounding requests (\cref{tab:data}). RefCOCO and COCO images \citep{lin2014microsoft} and GUI screenshots \citep{deng2023mind2web,wu2025osatlas,lin2025showui} pair boxes with choices and predicates. Deduplication, packing limits (8,000 tokens and eight questions), and overlap checks leave 1.70M records with 2.80M questions (\cref{app:decontamination}).

\input{tables/data}

For hard or soft targets $y$, we combine cross-entropy with Brier loss \citep{brier1950verification}, adding the ranked probability score only for ordinal questions \citep{epstein1969scoring}.
\begin{equation}
\label{eq:sft}
\mathcal{L}_\text{dec}=-\sum_{k=1}^{K}y_k\log p_k+w_\text{Brier}\sum_{k=1}^{K}(p_k-y_k)^2
+\frac{w_\text{RPS}}{K-1}\sum_{j=1}^{K-1}\Bigl(\sum_{k\le j}(p_k-y_k)\Bigr)^2 .
\end{equation}
We average decision losses over labeled questions in the global batch and add $\mathcal{L}_\text{box}$ once per box. We first train the heads with the backbone frozen, then fine-tune jointly, using PyTorch FSDP at 27B \citep{zhao2023pytorch}.

%% file: tables/data.tex
% Training data.
% REAL: Valen15_Data_Summary.md (source-list statistics, 2026-11-18).
\begin{table}[tb]
\caption{\textbf{Training data.} The first three rows give counts before filtering.}
\label{tab:data}
\vskip 0.06in
\tablestyle{5pt}{1.22}
\begin{tabularx}{\textwidth}{>{\raggedright\arraybackslash}l >{\raggedright\arraybackslash}X r r r}
\toprule
\rowcolor{vthead}
\textbf{Data Block} & \textbf{Primary Coverage} & \textbf{Records} & \textbf{Questions} & \textbf{Images} \\
\midrule
1.0 decision corpus   & Multi-question image \& text decisions & 801K  & 1.05M & 251K \\
Typed text \& vision  & Reasoning, language understanding, tools, moderation, docs, GUI & 990K  & 2.56M & 86K  \\
Grounding \taggreen{NEW} & RefCOCO/COCO boxes, Mind2Web, OS-Atlas, ShowUI & 191K  & 654K  & 152K \\
\midrule
\rowcolor{vtbggray}
\textbf{Total (source lists)} & Before deduplication, 8-question split, and 8K-token cap & \textbf{1.98M} & \textbf{4.26M} & \textbf{489K} \\
\ours
\textbf{Trained mixture} & After deduplication, capping, and decontamination & \textbf{1.70M} & \textbf{2.80M} & -- \\
\bottomrule
\end{tabularx}
\end{table}

%% file: sections/4_scaling.tex
\section{Predictable Scaling}
\label{sec:scaling}

\begin{figure}[tbp]
\centering
\includegraphics[width=\textwidth]{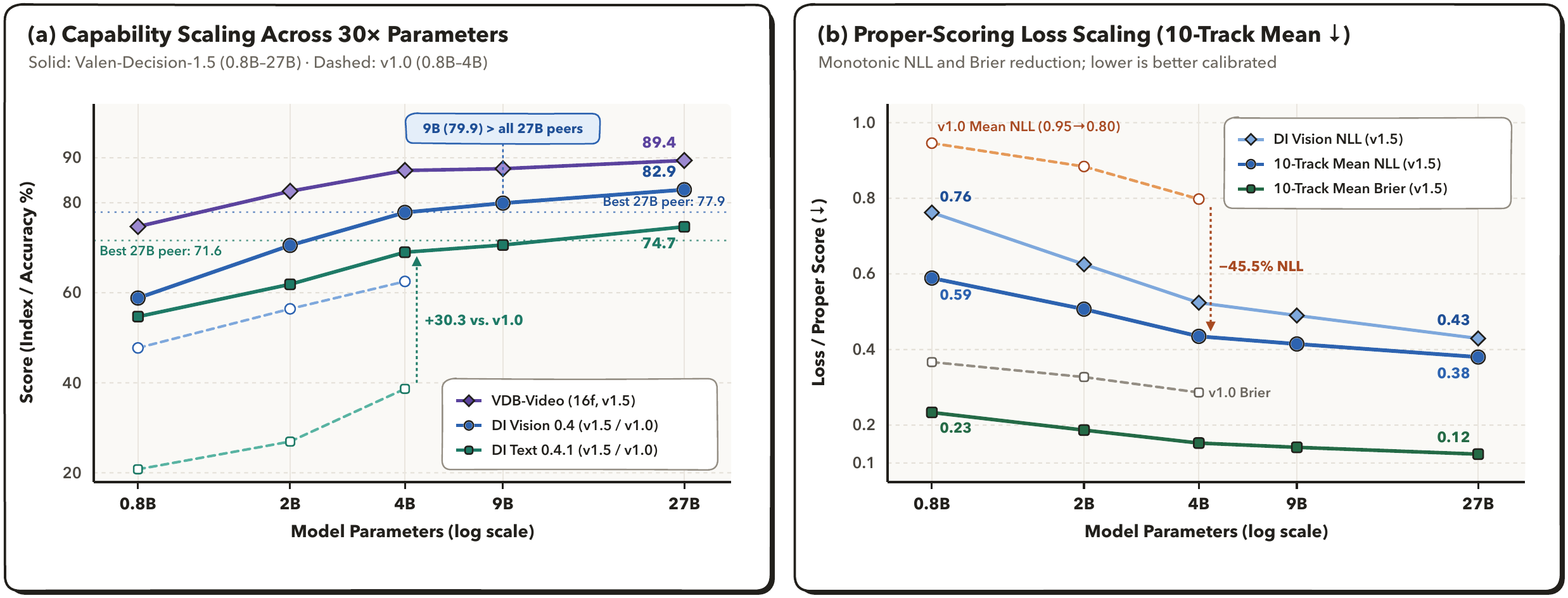}
\caption{\textbf{Scaling with parameter count.} (a) Decision Index and 16-frame video scores for v1.5 (solid) and available v1.0 comparisons (dashed). (b) Mean losses across ten tracks and DI Vision negative log-likelihood.}
\label{fig:scaling}
\end{figure}

Across a $30\times$ range in parameter count, all five sizes share the same mask and training objective. We compare their scores and probability estimates on the same ten tracks (\cref{fig:scaling,tab:scaling}).

\subsection{Capability Across Sizes and Generations}
\label{sec:scaling-cap}

The unweighted ten-track mean rises at every step from 75.46 to 87.63. DI Vision gains 24.1 points, DI Text 20.0, JevBench 17.3, and 16-frame video 14.7. ZhDecisionBench departs from this pattern, peaking at 92.72\% at both 4B and 9B before slipping to 91.65\% at 27B.

On DI Vision, 4B scores 77.85, ahead of four of the five 27B peers in \cref{tab:main} and 0.08 behind WeMM-JEV-27B. At 79.93, 9B exceeds the best peer by two points.

At matched sizes (0.8B, 2B, 4B), v1.5 gains 11.0--12.1 points on average over v1.0. The largest gains are on DI Text (30.3--34.9 points) and Procedural Typed Decisions (26.7--30.2). The 0.8B model now exceeds the previous 4B mean of 73.62, although it still trails that model on video.

\subsection{Probability Quality}
\label{sec:scaling-loss}

Mean negative log-likelihood (NLL) falls monotonically from 0.5890 to 0.3802 and mean Brier score from 0.2336 to 0.1233. At matched sizes, mean NLL falls 38--46\% relative to v1.0. Expected calibration error (ECE) varies within 0.032--0.041 across sizes, down from 0.074--0.098. On DI Vision, NLL falls from 0.7623 to 0.4293 and ECE from 0.0443 to 0.0123. On DecisionBench, ECE falls from 0.175--0.241 in v1.0 to 0.009--0.014 in v1.5.

The lowest mean ECE occurs at 9B (0.032). At 27B, ECE rises to 0.036 even as Brier score falls from 0.141 to 0.123. ECE compares confidence with observed accuracy in bins, whereas Brier score measures error across the full distribution.

\input{tables/scaling}

%% file: tables/scaling.tex
% Full-family scaling table across all 10 JevalKit tracks (v1.5 0.8B--27B and v1.0 0.8B--4B).
% REAL: JevalKit-Leaderboard/data/leaderboard.json (2026-11-10 snapshot, commit c61a32ee).
\begin{table}[tbp]
\caption{\textbf{JevalKit, November~10.} The first ten columns give two public DI indices and eight accuracies (\%). The last four give unweighted means. \best{Blue} marks the best value.}
\label{tab:scaling}
\vskip 0.06in
\centering
\fontsize{7.1}{9.4}\selectfont
\setlength{\tabcolsep}{1.5pt}
\renewcommand{\arraystretch}{1.22}
\resizebox{\textwidth}{!}{%
\begin{tabular}{l ccccc ccccc | cccc}
\toprule
\rowcolor{vthead}
\textbf{Model} & \makecell{\textbf{DI}\\\textbf{Vis.}} & \makecell{\textbf{DI}\\\textbf{Text}} & \makecell{\textbf{VDB}\\\textbf{Img}} & \makecell{\textbf{VDB}\\\textbf{Vid}} & \makecell{\textbf{Typed}\\\textbf{Dec.}} & \makecell{\textbf{JevAlt}\\\textbf{Bench}} & \makecell{\textbf{Dec.}\\\textbf{Bench}} & \makecell{\textbf{Proc.}\\\textbf{TD}} & \makecell{\textbf{ZhDec.}\\\textbf{Bench}} & \makecell{\textbf{Jev}\\\textbf{Bench}} & \makecell{\textbf{Avg.}\\\textbf{(\up)}} & \makecell{\textbf{NLL}\\\textbf{(\down)}} & \makecell{\textbf{Brier}\\\textbf{(\down)}} & \makecell{\textbf{ECE}\\\textbf{(\down)}} \\
\midrule
\rowcolor{vtbggray}
\multicolumn{15}{l}{\textbf{\vone{} (Causal Full Attention, 1.0 Corpus)}} \\
1.0-0.8B & 47.76 & 20.79 & 75.82 & 79.01 & 58.35 & 82.74 & 61.18 & 58.66 & 82.44 & 77.49 & 64.42 & 0.946 & 0.367 & 0.098 \\
1.0-2B   & 56.44 & 26.95 & 80.47 & 82.74 & 62.95 & 85.27 & 62.50 & 61.96 & 86.72 & 82.68 & 68.87 & 0.884 & 0.327 & 0.096 \\
1.0-4B   & 62.52 & 38.68 & 83.12 & 87.43 & 69.55 & 88.14 & 67.23 & 68.86 & 87.15 & 83.55 & 73.62 & 0.798 & 0.286 & 0.074 \\
\midrule
\rowcolor{vtbggray}
\multicolumn{15}{l}{\textbf{\vtwo{} (\mask{bbox\_blocks}, Expanded Corpus + Grounding)}} \\
1.5-0.8B & 58.84 & 54.71 & 77.76 & 74.72 & 68.00 & 88.82 & 79.79 & 88.40 & 89.08 & 74.46 & 75.46 & 0.589 & 0.234 & 0.035 \\
1.5-2B   & 70.54 & 61.89 & 83.53 & 82.56 & 73.05 & 91.44 & 81.90 & 92.20 & 91.22 & 80.95 & 80.93 & 0.507 & 0.187 & 0.035 \\
1.5-4B   & 77.85 & 69.01 & 86.76 & 87.19 & 76.70 & 93.64 & 83.33 & 95.57 & \best{92.72} & 83.12 & 84.59 & 0.435 & 0.153 & 0.041 \\
1.5-9B   & 79.93 & 70.61 & 89.71 & 87.58 & 77.80 & 93.81 & 83.34 & 95.71 & \best{92.72} & 86.15 & 85.74 & 0.415 & 0.141 & \best{0.032} \\
\ours
\textbf{1.5-27B} & \best{82.91} & \best{74.66} & \best{89.94} & \best{89.40} & \best{79.40} & \best{95.22} & \best{84.13} & \best{97.19} & 91.65 & \best{91.77} & \best{87.63} & \best{0.380} & \best{0.123} & 0.036 \\
\bottomrule
\end{tabular}}
\end{table}

%% file: sections/5_capabilities.tex
\section{Capabilities}
\label{sec:capabilities}

\subsection{Evaluation Protocol}
\label{sec:eval-protocol}

We use the official DI kits and JevalKit \citep{jevalkit2026} for the tracks in \cref{tab:benchmarks}. JevalKit fixes dataset hashes and candidate order, hides labels from adapters, and records coverage. Unsupported inputs count as errors. We score argmax predictions at $T=1$ without test-set fitting. DI reports chance-corrected indices (zero at chance) and limits Vision inputs to 1.64 megapixels. VDB-Video uses 16 frames.

\begin{figure}[tbp]
\centering
\includegraphics[width=\textwidth]{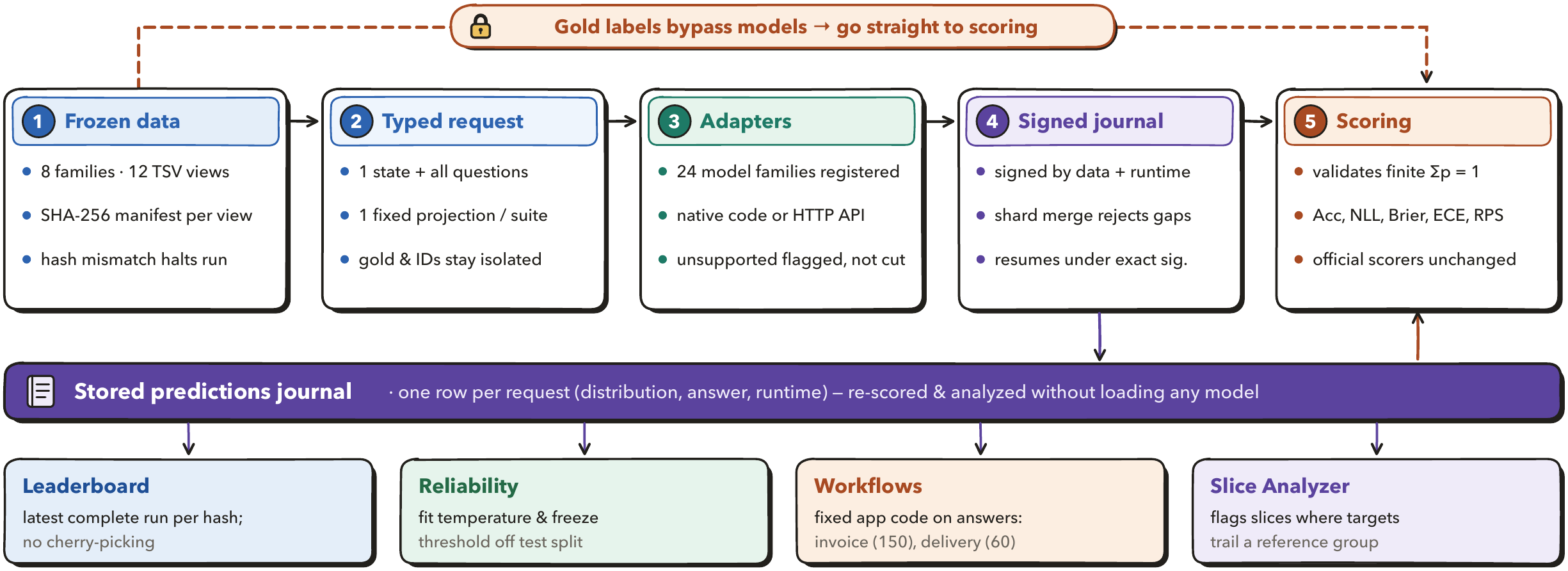}
\caption{\textbf{JevalKit.} Only the scorer sees gold labels. Signed predictions support offline calibration, workflow evaluation, and slice analysis (\cref{app:benchmarks}).}
\label{fig:jevalkit}
\end{figure}

All six 27B-class models receive identical prompts and media settings on the seven shared JevalKit tracks. For DI, we use Pplx-Decider v1.2 where the board lists it (v1.1 elsewhere) and evaluate Xing-VL2.0-Decision locally on Text with the official kit.

\input{tables/benchmarks}

\subsection{Comparison at 27B}
\label{sec:main-results}

\input{tables/main}

\vtwo{}-27B leads on eight of nine shared tracks, averaging 87.43 against 84.78 for WeMM-JEV-27B (\cref{tab:main}). It scores 82.83 on DI Vision and 74.64 on DI Text, ahead of the strongest peer on each by 4.90 and 3.02 points. JevBench is the sole exception, with a gap of one task out of 231. DecisionBench accuracy includes 2.2\% unanswered requests as errors.

Among 81 public DI Vision entries, 27B ranks first on Hateful Memes, R-Bench-M, and BLINK and second on Key Information Extraction (\cref{tab:di-vision-top}).

Its largest leads over 27B peers are on R-Bench-M (+28.5) and Hateful Memes (+16.5), where interpreting text in the context of the image matters. On the separate 16-frame video track it reaches 89.40\% (\cref{tab:scaling}).

\subsection{Calibration and Selective Automation}
\label{sec:calibration}

Across the seven tracks with peer distributions, 27B reduces mean Brier score by 32--41\% and NLL by 23--35\% relative to the five peers (\cref{tab:calibration}). Its mean ECE is 0.0404. On DecisionBench alone, peers' ECE is 4.7--10.1 times as high (0.0488--0.1051 versus 0.0104).

\begin{figure}[tbp]
\centering
\includegraphics[width=\textwidth]{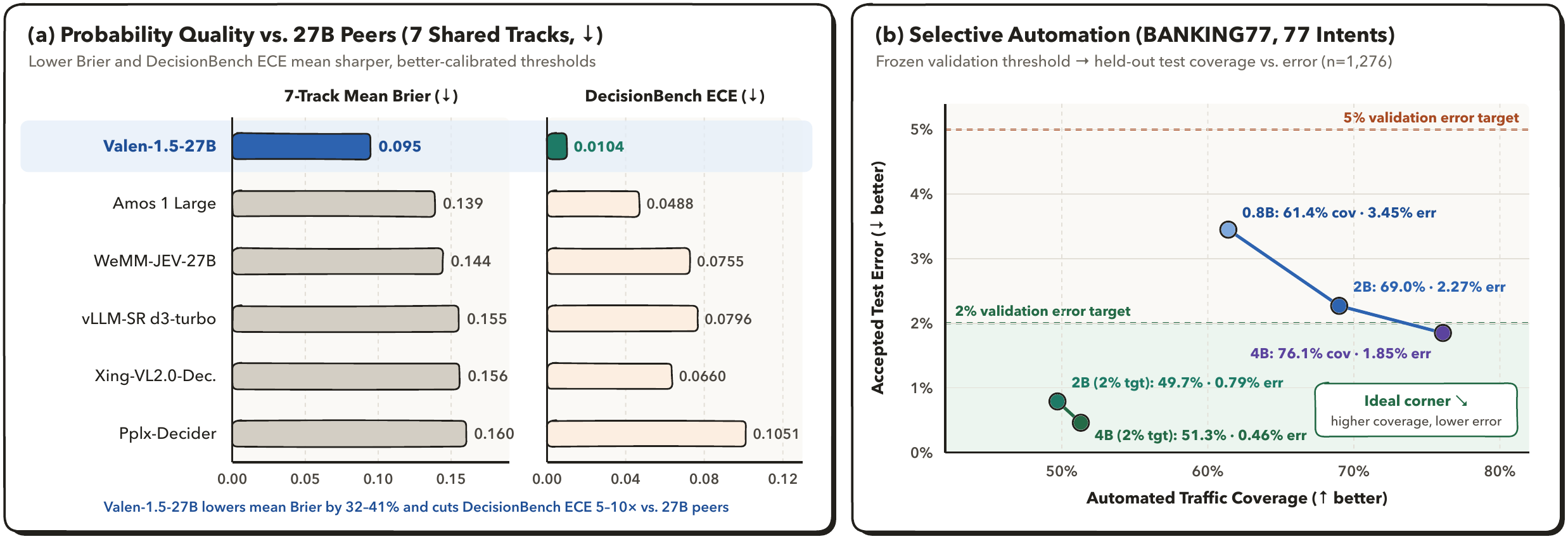}
\caption{\textbf{Confidence and coverage.} (a) Lower scores indicate better probability estimates. (b) Each point shows test coverage and error among accepted BANKING77 tickets at a fixed validation threshold.}
\label{fig:calibration}
\end{figure}

TypedDecisions illustrates why the target matters. Against annotator distributions, 27B reduces Brier score from WeMM-JEV's 0.1838 to 0.0522 and NLL from 1.3804 to 0.8733. Its ECE of 0.1402 instead compares peak confidence with agreement on the modal label (\cref{app:slices}).

\input{tables/calibration}

\paragraph{Routing with a fixed error budget.}
On BANKING77 \citep{casanueva2020efficient}, we chose thresholds on validation data and froze them for 1,276 held-out tickets across 77 intents (\cref{fig:calibration}). At a 5\% target, 0.8B, 2B, and 4B accepted 783, 881, and 971 tickets with 27, 20, and 18 errors. For 4B this gives 76.1\% coverage at 1.85\% error.

Tightening the target to 2\% reduced 4B coverage to 51.3\% with three errors in 654 accepted tickets (0.46\%). The 2B model made five errors in 634, and 0.8B deferred every ticket. At 1\%, all three deferred every ticket.

\subsection{Rule Execution, Lookup, and Latency}
\label{sec:procedural}

At 0.8B, routing with 36--58 rules reaches 99\% accuracy and lookup in 4,000--16,000 characters reaches 96\%. The corresponding peer medians are 8\% and 38\% (\cref{tab:procedural}). Combining numbers remains harder, improving from 66\% at 0.8B to 81\% at 4B.

\input{tables/procedural}

After warm-up, mean request latency across five text tracks ranges from 38--52\,ms at 0.8B--2B through 49--81\,ms at 4B--9B to 96--182\,ms at 27B. Across sizes, DI Vision averages 602--622\,ms and video 1.11--1.41\,s per clip.

\subsection{Single-Pass Visual Grounding}
\label{sec:grounding-results}

Each of 13 COCO requests combined two or three RefCOCO or RefCOCOg expressions with the other three question types. On one GPU, 27B answered six or seven questions per image in 142\,ms on average (137\,ms median, about 22\,ms per answer). Requests averaged 604 tokens (521--680) and peak memory was 49.1\,GB.

Of 30 predictions, 27 met both intersection-over-union (IoU) thresholds of 0.50 and 0.75. Mean IoU was 0.83, median IoU was 0.90, and 28 centers fell inside the reference box. The model missed two cats and the car closest to the camera (IoU 0.39, confidence 0.92). All three had high in-box mass, close to the 0.95 mean for hits (\cref{sec:cases}).

%% file: tables/benchmarks.tex
% Evaluation suites. Question counts are REAL (ablation-block-bidir/report/summary.md, di_split.json).
\begin{table}[tbp]
\caption{\textbf{Ten evaluation tracks.} Counts cover hard labels in the November~10 snapshot. \Cref{tab:ablation-mask} reports paired sample sizes.}
\label{tab:benchmarks}
\vskip 0.06in
\tablestyle{5pt}{1.20}
\begin{tabularx}{\textwidth}{>{\raggedright\arraybackslash}l r >{\raggedright\arraybackslash}X c}
\toprule
\rowcolor{vthead}
\textbf{Benchmark} & \textbf{Questions} & \textbf{Modality \& Scope} & \textbf{Scorer} \\
\midrule
\rowcolor{vtbggray}
\multicolumn{4}{l}{\textbf{Vision \& Multimodal Tracks}} \\
DI Vision 0.4        & 12{,}210  & Image, 11 public suites (1.64M-pixel budget) & \tagblue{Official} \\
VDB-Image            & 1{,}700   & Image decisions (VisualDecisionBench)     & \taggreen{JevalKit} \\
VDB-Video            & 7{,}143   & Video, 16 frames (full family \& ablation) & \taggreen{JevalKit} \\
\midrule
\rowcolor{vtbggray}
\multicolumn{4}{l}{\textbf{Text \& Multilingual Tracks}} \\
DI Text 0.4.1        & 274{,}732 & Text, 5 areas (140,178 requests)          & \tagblue{Official} \\
JevBench, public     & 231       & Text, 3 difficulty tiers                  & \tagblue{Official} \\
JevAltBench          & 8{,}434   & Text, English / Turkish / German          & \taggreen{JevalKit} \\
TypedDecisions       & 2{,}000   & Text, 400 shared states (5 questions each)& \taggreen{JevalKit} \\
DecisionBench        & 23{,}900  & Text, 43 tasks across 3 primitives        & \taggreen{JevalKit} \\
Procedural Typed Dec.& 54{,}840  & Text, 18 rule-execution task types        & \taggreen{JevalKit} \\
ZhDecisionBench      & 467       & Text, Chinese routing / moderation / score& \taggreen{JevalKit} \\
\bottomrule
\end{tabularx}
\end{table}

%% file: tables/main.tex
% Main comparison at the 27B scale.
% REAL. Valen and baseline accuracies: Valen/Valen15Eval/figures/bench_results_table.md (JevalKit, our runs).
% Decision Index: Valen = our run of the official kit; baselines = public board snapshot 2026-11-06.
\begin{table}[t!]
\caption{\textbf{27B comparison, November~6 DI snapshot.} Other columns show accuracy. Superscripts indicate coverage (a~99.6\%, b~98.9\%, c~95.5\%, d~97.8\%). Missing answers count as errors. \best{Blue} marks the best score and \second{underlining} the runner-up.}
\label{tab:main}
\vskip 0.06in
\centering
\fontsize{7.8}{10}\selectfont
\setlength{\tabcolsep}{1.25pt}
\renewcommand{\arraystretch}{1.24}
\begin{tabular}{l cc ccccccc c}
\toprule
\rowcolor{vthead}
& \multicolumn{2}{c}{\textbf{Decision Index}} & \multicolumn{7}{c}{\textbf{JevalKit Benchmarks (Accuracy \%)}} & \\
\rowcolor{vthead}
\textbf{Model (27B Class)} & \textbf{Vision} & \textbf{Text} & \makecell{\textbf{Typed}\\\textbf{Dec.}} & \makecell{\textbf{VDB}\\\textbf{Image}} & \makecell{\textbf{JevAlt}\\\textbf{Bench}} & \makecell{\textbf{Decision}\\\textbf{Bench}} & \makecell{\textbf{Proc.}\\\textbf{TD}} & \makecell{\textbf{ZhDec.}\\\textbf{Bench}} & \makecell{\textbf{Jev}\\\textbf{Bench}} & \textbf{Avg.} \\
\midrule
WeMM-JEV-27B           & \second{77.93} & 69.37          & 74.45          & \second{87.12}\cov{a} & \second{92.54} & \second{82.47} & \second{96.55} & 90.36          & \best{92.21}   & \second{84.78} \\
\rowcolor{vtbggray!60}
Xing-VL2.0-Decision    & 77.70          & 60.50          & \second{76.40} & 86.06          & 91.72          & 79.11\cov{b} & 88.60         & 88.65          & 89.18          & 81.99 \\
Pplx-Decider v1.1      & 77.25          & 67.74          & 73.60          & 86.94          & 92.19          & 74.65\cov{c} & 94.61         & \second{91.43} & 89.18          & 83.07 \\
\rowcolor{vtbggray!60}
vLLM-SR d3-turbo v1.1  & 76.84          & \second{71.62} & 72.40          & 85.35\cov{a} & 91.06         & 80.73\cov{b} & 95.11         & 89.72          & 90.04          & 83.65 \\
Amos 1 Large           & 76.10          & 64.94          & 75.55          & 86.71          & 91.74          & 78.77          & 93.65          & \second{91.43} & \second{91.77} & 83.41 \\
\midrule
\ours
\textbf{Valen-Decision-1.5-27B} & \best{82.83} & \best{74.64} & \best{79.40} & \best{89.88} & \best{95.21} & \best{84.11}\cov{d} & \best{97.20} & \best{91.86} & \second{91.77} & \best{87.43} \\
\rowcolor{vtbggray}
\textit{$\Delta$ vs.\ best 27B peer} & \dpos{4.90} & \dpos{3.02} & \dpos{3.00} & \dpos{2.76} & \dpos{2.67} & \dpos{1.64} & \dpos{0.65} & \dpos{0.43} & \dneg{--0.44} & \dpos{2.65} \\
\bottomrule
\end{tabular}
\end{table}

%% file: tables/calibration.tex
% Calibration, proper-scoring, and latency comparison across the 7 shared JevalKit tracks at 27B scale.
% REAL: JevalKit-Leaderboard/data/leaderboard.json (2026-11-10 snapshot).
\begin{table}[tb]
\caption{\textbf{Probability metrics for the seven JevalKit tracks in \cref{tab:main}.} DI omits peer distributions. Latency spans the five text tracks excluding JevBench. Blue and underlining mark first and second place.}
\label{tab:calibration}
\vskip 0.06in
\tablestyle{4.0pt}{1.22}
\begin{tabularx}{\textwidth}{>{\raggedright\arraybackslash}X cccc ccc}
\toprule
\rowcolor{vthead}
& \multicolumn{3}{c}{\textbf{7-Track Mean (\down)}} & \multicolumn{3}{c}{\textbf{Representative Slices (\down)}} & \\
\rowcolor{vthead}
\textbf{Model (27B Class)} & \textbf{Brier} & \textbf{NLL} & \textbf{ECE} & \makecell{\textbf{Dec.Bench}\\\textbf{ECE}} & \makecell{\textbf{TypedDec.}\\\textbf{Brier}} & \makecell{\textbf{JevAlt}\\\textbf{Brier}} & \makecell{\textbf{Text Lat.}\\\textbf{(ms/req)}} \\
\midrule
WeMM-JEV-27B          & 0.1443 & 0.5461 & 0.0475 & 0.0755 & 0.1838 & 0.0871 & 98--311 \\
\rowcolor{vtbggray!60}
Xing-VL2.0-Decision   & 0.1559 & 0.5066 & 0.0497 & 0.0660 & 0.0778 & 0.0899 & 108--444 \\
Pplx-Decider          & 0.1603 & 0.5630 & 0.0516 & 0.1051 & 0.1692 & 0.0896 & \second{76--259} \\
\rowcolor{vtbggray!60}
vLLM-SR d3-turbo      & 0.1554 & 0.5345 & \second{0.0461} & 0.0796 & 0.1675 & 0.0977 & 167--278 \\
Amos 1 Large          & \second{0.1389} & \second{0.4792} & 0.0547 & \second{0.0488} & \second{0.0711} & \second{0.0831} & 88--265 \\
\midrule
\ours
\textbf{\vtwo{}-27B}  & \best{0.0947} & \best{0.3670} & \best{0.0404} & \best{0.0104} & \best{0.0522} & \best{0.0427} & \best{96--182} \\
\bottomrule
\end{tabularx}
\end{table}

%% file: tables/procedural.tex
% Procedural Typed Decisions slice breakdown for compact models (0.8B--4B).
% REAL: valen-team.github.io/docs/valen/known-limitations.md (Nov 2026 JevalKit runs).
\begin{table}[tb]
\caption{\textbf{Procedural Typed Decisions accuracy (\%).} Peer medians cover Intern-Decision and StartLux v1.1 (0.8B, 2B, 4B each) and Liquid d1 3B.}
\label{tab:procedural}
\vskip 0.06in
\tablestyle{4.4pt}{1.20}
\begin{tabularx}{\textwidth}{>{\raggedright\arraybackslash}X ccc}
\toprule
\rowcolor{vthead}
\textbf{Task Slice (Procedural Typed Decisions)} & \makecell{\textbf{\vtwo{}}\\\textbf{0.8B / 2B / 4B}} & \makecell{\textbf{\vone{}}\\\textbf{0.8B / 2B / 4B}} & \makecell{\textbf{$\le$4B Peers}\\\textbf{(Median)}} \\
\midrule
Route by rule table: 4--7 rules (1 cond.)       & \best{100 / 100 / 100} & 77 / 76 / 97 & 87 \\
\quad 8--13 rules (up to 2 cond.)               & \best{100 / 100 / 100} & 30 / 34 / 79 & 60 \\
\quad 14--23 rules (up to 3 cond.)              & \best{100 / 100 / 100} & 15 / 17 / 63 & 36 \\
\quad 36--58 rules (up to 4 cond.)              & \best{99 / 100 / 100}  &  5 /  4 / 29 &  8 \\
\midrule
Find record by ID: $<$1{,}000 chars             & \best{100 / 100 / 100} & 93 / 92 / 97 & 96 \\
\quad 1{,}000--4{,}000 chars                    & \best{99 /  99 / 100}  & 47 / 49 / 62 & 55 \\
\quad 4{,}000--16{,}000 chars                   & \best{96 /  97 / 100}  & 33 / 34 / 40 & 38 \\
\midrule
Apply written rules to structured record        & \best{97 /  99 /  99}  & 70 / 74 / 74 & 79 \\
Infer fact from counts \& conflicting reports   & \best{94 /  97 /  97}  & 59 / 56 / 62 & 69 \\
\rowcolor{red!5}
Combine numbers (durations, balances, totals)   & 66 /  74 /  81         & 46 / 49 / 57 & 62 \\
\bottomrule
\end{tabularx}
\end{table}

%% file: sections/6_analysis.tex
\section{Ablations and Diagnostic Analysis}
\label{sec:analysis}

\subsection{Paired Attention Mask Ablation}
\label{sec:ablation-mask}

\input{tables/ablation_mask}

We trained two 0.8B models on the same 955K image and text examples (382M tokens) with the same seed and v1.0 recipe. Each ran one epoch of head warm-up and one of joint training. Only the full-attention mask changed, from \mask{causal} to \mask{block\_bidirectional}.

This tests the two-block mask \citep{kirkby2026mammoth} on packed questions. The released \mask{bbox\_blocks} policy was outside this comparison.

\begin{figure}[tb]
\centering
\includegraphics[width=\textwidth]{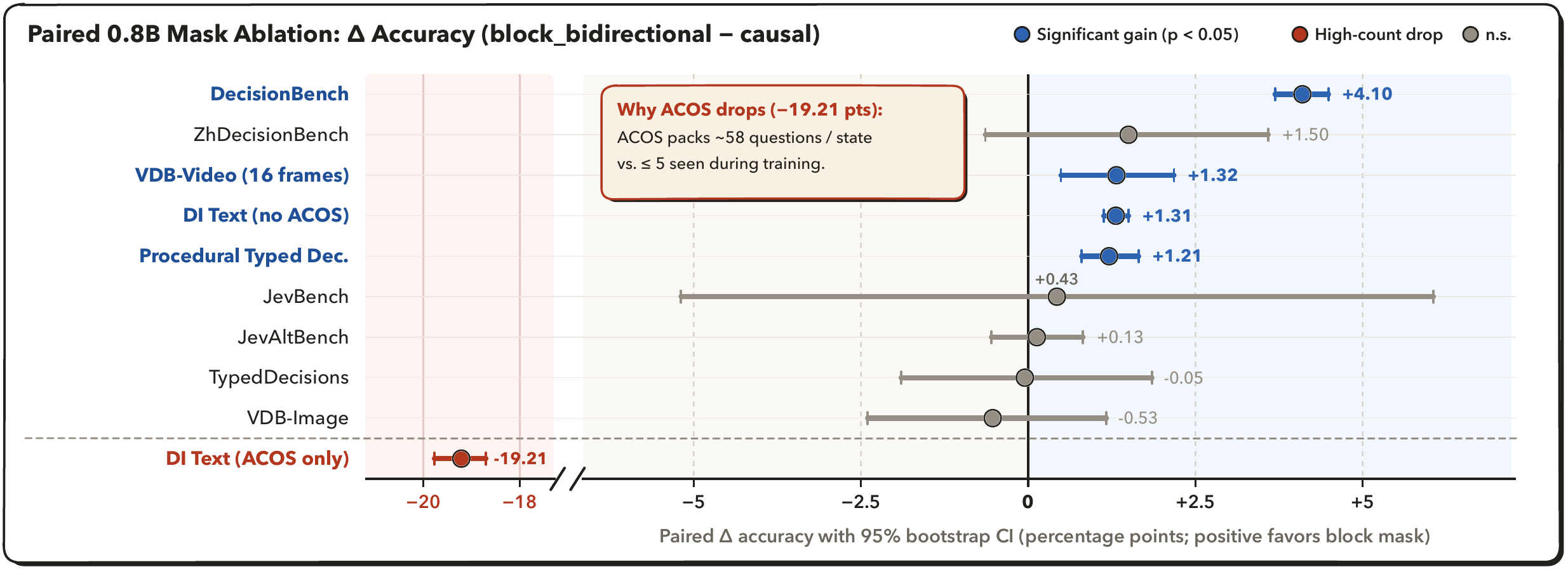}
\caption{\textbf{Paired accuracy changes at 0.8B.} Bars show 95\% bootstrap intervals. Blue marks significant gains ($p<0.05$). The broken axis accommodates ACOS.}
\label{fig:ablation}
\end{figure}

With paired McNemar tests \citep{mcnemar1947note} and 95\% question-level bootstrap intervals (\cref{tab:ablation-mask,fig:ablation}), we find significant gains on DecisionBench (+4.10 points), VDB-Video (+1.32), and Procedural Typed Decisions (+1.21). Training took 2.3\% longer at the same peak memory (37.9\,GiB) and ended at a lower loss (0.2759 versus 0.2823).

The video gain ($p=0.006$) is consistent with early frames gaining access to later motion. Single images already have global patch attention in the vision encoder and show no significant change ($-0.53$, $p=0.60$).

\paragraph{Why the text index and accuracy diverge.}
The DI Text index rises 1.59 points, yet accuracy across all questions drops 5.50 points. The weighted index excludes ACOS, an aspect-sentiment suite accounting for 91,092 questions. Outside ACOS, accuracy improves 1.31 points. On ACOS, the block mask corrects 560 answers but breaks 18,061, a net loss of 19.21 points.

ACOS packs about 58 questions per state against at most five in training. Each readout can therefore see 57 other questions. This mismatch suggests a risk for the released mask, which also connects non-box questions but trains on blocks of up to eight. The measured loss applies to the paired ablation.

\begin{figure}[tb]
\centering
\includegraphics[width=\textwidth]{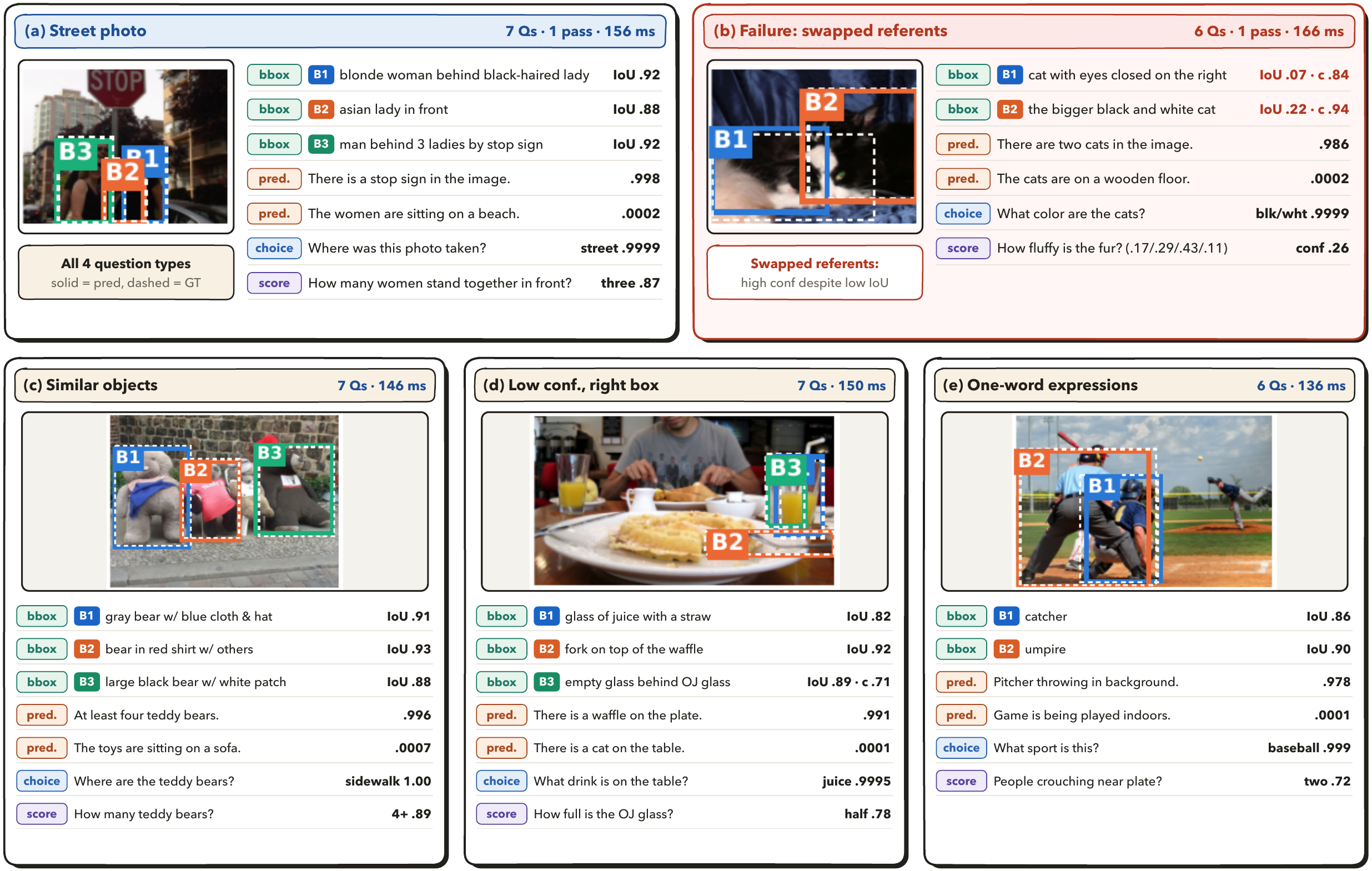}
\caption{\textbf{Five mixed requests at 27B.} Each panel shows one forward pass. Solid boxes mark predictions and dashed white boxes mark references. Timing uses one GPU.}
\label{fig:cases}
\end{figure}

\subsection{What Box Confidence Measures}
\label{sec:cases}

In \cref{fig:cases}a, a 156\,ms pass localizes three players (IoU 0.88--0.92) and assigns 0.87 probability to a count of three. Panels (c) and (e) show similar objects and role labels resolved from scene layout.

In (b), the model swaps two cats (IoU 0.07 and 0.22) with confidences of 0.84 and 0.94. In (d), an accurate glass box (IoU 0.89) receives only 0.71 because its tight boundary excludes peripheral mass. The reference box contains 0.88. In-box mass measures spatial concentration and can mislead in either direction.

%% file: tables/ablation_mask.tex
% Attention-mask ablation at 0.8B.
% REAL: Valen/ablation-block-bidir/report/{results.md,summary.md,di_split.json}.
\begin{table}[tb]
\caption{\textbf{Paired 0.8B ablation.} $\Delta$ compares \mask{block\_bidirectional} with \mask{causal} (paired bootstrap intervals, McNemar's test). DecisionBench accuracy differs by 4.05 points. The reported paired accuracy gain is 4.10 over 23,649 questions.}
\label{tab:ablation-mask}
\vskip 0.06in
\tablestyle{4.2pt}{1.20}
\begin{tabularx}{\textwidth}{>{\raggedright\arraybackslash}X r cc r c l}
\toprule
\rowcolor{vthead}
\textbf{Benchmark} & \textbf{Pairs} & \textbf{\mask{causal}} & \textbf{\mask{block}} & \textbf{$\Delta$} & \textbf{95\% CI} & \textbf{$p$} \\
\midrule
DecisionBench               & 23{,}649  & 57.23 & \best{61.28} & \dpos{4.10} & $[+3.69, +4.49]$ & $3\times10^{-85}$ \\
VDB-Video (16 frames)       & 7{,}143   & 70.78 & \best{72.10} & \dpos{1.32} & $[+0.49, +2.18]$ & 0.006 \\
Procedural Typed Decisions  & 54{,}840  & 56.71 & \best{57.92} & \dpos{1.21} & $[+0.80, +1.65]$ & $1\times10^{-8}$ \\
ZhDecisionBench             & 467       & 83.73 & 85.22 & \dmut{$+1.50$} & $[-0.64, +3.59]$ & 0.27 \\
JevBench                    & 231       & 69.26 & 69.70 & \dmut{$+0.43$} & $[-5.19, +6.06]$ & 1.00 \\
JevAltBench                 & 8{,}434   & 81.44 & 81.57 & \dmut{$+0.13$} & $[-0.55, +0.82]$ & 0.72 \\
TypedDecisions              & 2{,}000   & 54.95 & 54.90 & \dmut{$-0.05$} & $[-1.90, +1.85]$ & 1.00 \\
VDB-Image                   & 1{,}700   & 73.94 & 73.41 & \dmut{$-0.53$} & $[-2.40, +1.17]$ & 0.60 \\
\midrule
\rowcolor{vtbggray}
\multicolumn{7}{l}{\textbf{Decision Index Text Breakdown}} \\
DI Text, index              & --        & 19.66 & \best{21.25} & \dpos{1.59} & -- & -- \\
DI Text, without ACOS       & 183{,}639 & --    & --           & \dpos{1.31} & $[+1.13, +1.50]$ & $<10^{-30}$ \\
DI Text, all questions      & 274{,}731 & \textbf{61.61} & 56.11 & \dneg{--5.50} & $[-5.81, -5.18]$ & $<10^{-30}$ \\
\rowcolor{red!6}
DI Text, ACOS \tagorange{($\approx$58 questions)} & 91{,}092  & \textbf{89.60} & 70.38 & \dneg{--19.21} & $[-19.77, -18.70]$ & $<10^{-30}$ \\
\midrule
\rowcolor{vtbggray}
\multicolumn{7}{l}{\textbf{Training Efficiency (382M Tokens, Identical Seed)}} \\
Training time (relative)    & --        & 1.000 & 1.023 & \multicolumn{3}{l}{\taggray{$+2.3\%$ wall-clock time}} \\
Final joint loss            & --        & 0.2823 & \best{0.2759} & \multicolumn{3}{l}{\taggray{$-0.0064$ lower loss}} \\
Peak memory (GiB)           & --        & 37.9  & 37.9  & \multicolumn{3}{l}{\taggray{identical peak memory}} \\
\bottomrule
\end{tabularx}
\end{table}

%% file: sections/7_limitations.tex
\section{Limitations and Deployment Mitigations}
\label{sec:limitations}

\subsection{Failure Modes}
\label{sec:failure-modes}

The BANKING77 results depend on the candidate set and the validation distribution. With no address-change option, 0.8B assigned a delivery-address request to shipment tracking with 99.1\% confidence. Even a 99\% threshold would admit this routing error.

An explicit \code{none} option can fail. Adding a greeting to a size-exchange request changed the answer from \code{none} to refunds (\cref{app:cases}).

The output summary can also hide uncertainty. An even split between ratings of zero and two gives a mean of one, a rating nobody chose. Likewise, a tight box can conceal a referent swap. A single frame may omit the event needed to judge a clip. \Cref{tab:mitigations} pairs these risks with checks at the point of use.

\input{tables/mitigations}

\subsection{Deciding When to Act}
\label{sec:mitigations}

Fit temperature and acceptance thresholds on separate, domain-matched splits. Measure coverage and error on held-out requests, including realistic greetings and out-of-scope intents. Route uncertain or \code{none} answers to a human or a deliberative model. Before an irreversible action, check a separate predicate in application code. For a click, verify the target on a crop. Keep arithmetic in code and split long question lists while reusing the prefix cache (\cref{app:system-card}).

%% file: tables/mitigations.tex
% Failure taxonomy and deployment mitigation playbook.
% REAL: Report ablation (ACOS), grounding case studies (fig8), and docs/valen/known-limitations.md.
\begin{table}[tb]
\caption{\textbf{Observed failures and recommended checks.} The ACOS estimate comes from the paired ablation.}
\label{tab:mitigations}
\vskip 0.06in
\tablestyle{4.0pt}{1.22}
\begin{tabularx}{\textwidth}{>{\raggedright\arraybackslash}p{3.0cm} >{\raggedright\arraybackslash}X >{\raggedright\arraybackslash}X}
\toprule
\rowcolor{vthead}
\textbf{Failure Mode} & \textbf{Measured Effect} & \textbf{Recommended Mitigation} \\
\midrule
Many questions & ACOS packs about 58 questions per state. Accuracy fell 19.21 points at 0.8B (\cref{sec:ablation-mask}). & Reuse the cached prefix across blocks of at most eight questions. Test \mask{question\_blocks} for isolation. \\
\rowcolor{vtbggray!60}
Missing option & Tracking receives 99.1\% for an unlisted address change (\cref{app:cases}). & Add a descriptive \code{none} option. For a single candidate use a \qtype{predicate}. \\
Conversational wording & A greeting shifts an exchange request from \code{none} to refunds. & Test greetings and closings. Check exclusions with a separate predicate. \\
\rowcolor{vtbggray!60}
Arithmetic & Combining numbers scores 66--81\% at 0.8B--4B, compared with 99--100\% on long rule tables. & Use the model for individual judgments and code for totals, durations, and comparisons. \\
Visual ambiguity & Swapped cats retain 0.84--0.94 confidence. Tiny objects may fall below grid resolution. & Crop small regions and verify the intended object before acting. \\
\rowcolor{vtbggray!60}
Ordinal scores and video & Averages hide polarized ratings. One frame can miss events. & Inspect level probabilities or ask binary questions. Use 16 frames or aggregate per-frame predictions. \\
\bottomrule
\end{tabularx}
\end{table}

%% file: sections/8_conclusion.tex
\section{Conclusion}
\label{sec:conclusion}

\vtwo{} shares a multimodal state across decisions and grounding in one pass. Larger models improve mean scores and probability estimates, but acting on those estimates still requires a complete candidate set and checks on the intended referent. Priorities include adaptive question isolation, referent-aware confidence, full-split evaluation on the RefCOCO family and ScreenSpot-Pro, and step-level routing and verification on agent trajectories collected with Roller \citep{team2026roller}.

%% file: sections/contributors.tex
\section{Contributors}
\label{sec:contributors}

Ziyu Liu\textsuperscript{1},
Penghui Yang\textsuperscript{1},
Shengyuan Ding\textsuperscript{2},
Yuhang Zang\textsuperscript{\dag}.

\vspace{4pt}
{\small \textsuperscript{1}Shanghai Jiao Tong University \quad
\textsuperscript{2}Fudan University\par}

\vspace{8pt}
\textsuperscript{\dag} Corresponding author\\
\textbf{Contact} \enspace Ziyu Liu,
\href{mailto:liuziyu77@sjtu.edu.cn}{\nolinkurl{liuziyu77@sjtu.edu.cn}}

\subsection*{Acknowledgments}
We thank \href{https://github.com/Valen-Team/Valen/issues/40}{John1231983 (Valen issue \#40)} for recommending block-bidirectional attention and pointing us to \href{https://huggingface.co/baselabs/elephant-1/blob/main/serve.patch}{Base Labs' Elephant-1 serving patch} and \href{https://github.com/vllm-project/vllm/pull/63114}{vLLM PR \#63114} by \mbox{simon-veitner-redhat} and contributors.

%% file: sections/app_evaluation.tex
\section{Evaluation Methodology}
\label{app:benchmarks}

JevalKit \citep{jevalkit2026} packages ten active tracks, combined VDB, and legacy DI Text~0.3 into twelve views (\cref{tab:jevalkit-views}). Each manifest records SHA-256 hashes, counts, upstream revision, license, and projection rules. Hash mismatches halt evaluation. We rebuild DI Vision locally from pinned sources for licensing reasons.

\begin{table}[htbp]
\caption{\textbf{Benchmark views and scoring rules.} Views may include soft targets. \Cref{tab:benchmarks} lists the hard labels used for accuracy.}
\label{tab:jevalkit-views}
\vskip 0.06in
\tablestyle{4.2pt}{1.45}
\begin{tabularx}{\textwidth}{>{\raggedright\arraybackslash}l c >{\raggedright\arraybackslash}X >{\raggedright\arraybackslash}X}
\toprule
\rowcolor{vthead}
\textbf{Family} & \textbf{Views} & \textbf{Label \& Modality Profile} & \textbf{Fixed Projection / Scoring Rule} \\
\midrule
Decision Index & 3 & Vision 0.4 (11 suites, 1.64M-pixel budget), Text 0.4.1 (5 areas), legacy 0.3 & Official chance-corrected weighted indices; unlabeled diagnostics marked \code{unscored} \\
VisualDecisionBench & 3 & Image (2{,}000 questions), Video 16 frames (7{,}143 questions), combined & Hard accuracy, NLL, Brier score, ordinal MAE, and RPS \\
JevBench & 1 & 231 public tasks (48 easy / 72 original / 111 hard) & Vendored official scorer with lexical argmax tie rule \\
TypedDecisions & 1 & 400 shared states $\times$ 5 questions (2{,}000 total) & Modal hard accuracy, KL divergence, and Brier score \\
DecisionBench & 1 & 43 tasks, 3 primitives (23{,}900 hard questions) & First binary candidate mapped to \qtype{predicate} true \\
Procedural TD & 1 & 18 rule-execution types (54{,}840 hard questions) & Exact rule accuracy; pure posteriors scored probabilistically \\
ZhDecisionBench & 1 & 378 Chinese states (467 questions) & Classification/rating accuracy and 15-bin ECE \\
JevAltBench & 1 & 3{,}116 English/Turkish/German states (8{,}434 questions) & Abstention flag mapped to explicit ``unknown'' candidate \\
\bottomrule
\end{tabularx}
\end{table}

Native and HTTP adapters cover 24 model families. Synthetic requests test that adapters preserve inputs and return finite probabilities in $[0,1]$ summing to $1\pm0.01$. We respect published context limits and count unsupported modalities, candidate counts, or lengths as errors without truncation. Accuracy includes every hard label. Calibration requires valid distributions. On DecisionBench, 27B returns 23,381 distributions for 23,900 questions. The 519 unsupported cases reduce accuracy but are excluded from ECE.

\newpage
\paragraph{Run protocol.}
We run each family in isolation and time requests after warm-up. Journals bind predictions to dataset, request, weight, and adapter hashes, protocol, and library versions. Resuming requires matching signatures. Merging rejects missing or duplicate IDs. The November~10 snapshot \citep{jevalkitspace2026} retains the latest complete measurement, yielding 301 eligible scores from 369 runs across 23 families and 38 configurations.

\begin{table}[H]
\caption{\textbf{DI Vision, November~6, 2026.} Margins compare with the best peer in \cref{tab:main}. Ranks cover all 81 public entries.}
\label{tab:di-vision-top}
\vskip 0.06in
\tablestyle{5pt}{1.43}
\begin{tabularx}{\textwidth}{>{\raggedright\arraybackslash}X c c c c}
\toprule
\rowcolor{vthead}
\textbf{Vision Sub-Suite} & \textbf{Best 27B Peer} & \textbf{\vtwo{}-27B} & \textbf{Margin} & \textbf{Public Rank} \\
\midrule
Hateful Memes & 57.6 & \best{74.1} & \dpos{16.5} & \tagblue{\#1 / 81} \\
R-Bench-M     & 39.0 & \best{67.5} & \dpos{28.5} & \tagblue{\#1 / 81} \\
BLINK         & 79.4 & \best{85.7} & \dpos{6.3}  & \tagblue{\#1 / 81} \\
KIE           & 93.8 & \best{96.5} & \dpos{2.7}  & \taggreen{\#2 / 81} \\
\bottomrule
\end{tabularx}
\end{table}

\paragraph{Offline analysis.}
Calibration fits a temperature, selects a threshold on a separate policy split, then measures test coverage and accepted error. Workflow evaluation compares actions and token costs on 150 invoice and 60 delivery cases. Slice analysis groups errors by modality, script, candidate count, question type, and state length.

%% file: sections/app_decontamination.tex
\section{Data Filtering and Decontamination}
\label{app:decontamination}

We deduplicate state-question pairs across sources, discard sequences longer than 8,000 tokens, and partition larger question sets into groups of at most eight with a shared identifier. The training limit on question count applies to each packed block, even when the entire request would fit within the model's 16K context window. A match on any key in \cref{tab:decontam} excludes the record. Perceptual hashes help catch resized and re-encoded images that evade byte matching.

\begin{table}[htbp]
\caption{\textbf{Exclusion rules for supervised training.} Three fingerprints supplement explicit checks on COCO IDs and ScreenSpot screenshots.}
\label{tab:decontam}
\vskip 0.06in
\tablestyle{4.5pt}{1.38}
\begin{tabularx}{\textwidth}{>{\raggedright\arraybackslash}l >{\raggedright\arraybackslash}X >{\raggedright\arraybackslash}X}
\toprule
\rowcolor{vthead}
\textbf{Fingerprint / Key} & \textbf{Target Modality} & \textbf{Exclusion Scope} \\
\midrule
Normalized text hash & Text states \& instructions & All JevalKit text benchmarks and Decision Index Text 0.4.1 \\
\rowcolor{vtbggray!60}
SHA-256 image hash & Exact image bytes & Decision Index Vision 0.4, VDB-Image, and ScreenSpot screenshots \\
64-bit perceptual hash & Near-duplicate / re-encoded images & Cross-codec and resized copies of evaluation images \\
\rowcolor{vtbggray!60}
COCO image ID & Grounding natural images & All RefCOCO, RefCOCO+, and RefCOCOg validation/test splits (incl.\ 13 demo images) \\
ScreenSpot hash & GUI grounding screenshots & All ScreenSpot / ScreenSpot-Pro evaluation screens \\
\bottomrule
\end{tabularx}
\end{table}

Together these steps remove 14.1\% of records (1.98M to 1.70M) and 34.3\% of questions (4.26M to 2.80M). The aggregate counts in \cref{tab:data} cannot isolate individual benchmarks' overlap rates. The audit covers supervised training only. We could not audit the upstream Qwen pretraining corpora.

%% file: sections/app_slices.tex
\section{Question Types and Languages}
\label{app:slices}

\input{tables/slices}

\paragraph{Question type.}
On DecisionBench, 27B reaches 94.32\% on predicates and 83.95\% on choices, but only 47.47\% on exact ordinal levels (\cref{tab:slices}). Ordinal ECE reaches 0.166 on VDB-Image. Deterministic scoring poses less difficulty. On Procedural Typed Decisions, ordinal accuracy reaches 93.93\% with ECE 0.005 and ranked probability score 0.0065.

\paragraph{Annotator disagreement.}
On TypedDecisions, Brier scores of 0.043--0.063 coexist with hard-label ECE of 0.076--0.179. Matching annotator disagreement can lower the probability of the modal label even when the model selects it correctly. A predictor matching a 60--40 vote split assigns 0.60 to the winning label. Consistently picking the winner gives hard-label accuracy of 1.00 despite reproducing the vote distribution exactly.

\paragraph{Model size and language.}
Across English, Turkish, and German on JevAltBench, aggregate accuracy rises from 88.8\% to 95.2\% and Brier falls from 0.103 to 0.043 (\cref{tab:multilingual}). Over the same range, ECE rises from 0.024 to 0.041. These figures pool all three languages, so the aggregate gain need not hold for each language.

On ZhDecisionBench, 4B and 9B tie at 92.7\% accuracy. The 9B model has lower ECE (0.021 versus 0.034), while 4B has a slightly lower Brier score (0.104 versus 0.107). The 27B model scores 96.64\% on Chinese choices with ECE 0.014.

%% file: tables/slices.tex
% Per-question-type slice breakdown for Valen-Decision-1.5-27B and multilingual scaling.
% REAL: JevalKit-Leaderboard/data/leaderboard.json (2026-11-10 snapshot).
\begin{table}[htbp]
\caption{\textbf{Accuracy (\%) and probability metrics by question type at 27B.} TypedDecisions uses soft targets for Brier scores.}
\label{tab:slices}
\vskip 0.06in
\centering
\fontsize{9}{11}\selectfont
\setlength{\tabcolsep}{3pt}
\renewcommand{\arraystretch}{1.4}
\begin{tabularx}{\textwidth}{X ccc ccc ccc}
\toprule
\rowcolor{vthead}
& \multicolumn{3}{c}{\textbf{predicate (\code{noul})}} & \multicolumn{3}{c}{\textbf{choice}} & \multicolumn{3}{c}{\textbf{score (Ordinal)}} \\
\rowcolor{vthead}
\textbf{Benchmark (\vtwo{}-27B)} & \textbf{Acc} & \textbf{ECE} & \textbf{Brier} & \textbf{Acc} & \textbf{ECE} & \textbf{Brier} & \textbf{Acc} & \textbf{ECE} & \textbf{Brier} \\
\midrule
Procedural Typed Decisions & 98.15 & 0.003 & 0.024 & 98.34 & 0.009 & 0.020 & 93.93 & 0.005 & 0.079 \\
\rowcolor{vtbggray!60}
JevAltBench (EN/TR/DE)     & 96.61 & 0.012 & 0.037 & 95.47 & 0.058 & 0.046 & 84.42 & 0.160 & 0.064 \\
DecisionBench              & 94.32 & 0.008 & 0.088 & 83.95 & 0.012 & 0.192 & 47.47 & 0.045 & 0.482 \\
\rowcolor{vtbggray!60}
VDB-Video (16 frames)      & 93.98 & 0.013 & 0.084 & 90.96 & 0.030 & 0.132 & 81.67 & 0.036 & 0.252 \\
VDB-Image                  & 86.00 & 0.061 & 0.211 & 93.42 & 0.024 & 0.105 & 64.00 & 0.166 & 0.157 \\
\rowcolor{vtbggray!60}
TypedDecisions (soft ref.) & 88.17 & 0.076 & 0.043 & 77.50 & 0.154 & 0.063 & 74.25 & 0.179 & 0.051 \\
ZhDecisionBench (Chinese)  & 77.63 & 0.085 & 0.279 & 96.64 & 0.014 & 0.043 & 70.59 & 0.140 & 0.361 \\
\bottomrule
\end{tabularx}
\end{table}

\begin{table}[!b]
\caption{\textbf{Multilingual results by model size.} Accuracy uses percentages. Lower Brier scores and ECE are better. \best{Blue} marks the best value in each row at the precision shown.}
\label{tab:multilingual}
\vskip 0.06in
\tablestyle{5pt}{1.38}
\begin{tabularx}{\textwidth}{X l ccccc}
\toprule
\rowcolor{vthead}
\textbf{Track} & \textbf{Metric} & \textbf{0.8B} & \textbf{2B} & \textbf{4B} & \textbf{9B} & \textbf{27B} \\
\midrule
\multirow{3}{=}{\textbf{ZhDecisionBench}\\Chinese} & Accuracy (\up) & 89.1 & 91.2 & \best{92.7} & \best{92.7} & 91.7 \\
& Brier (\down) & 0.149 & 0.122 & \best{0.104} & 0.107 & \best{0.104} \\
& ECE (\down) & 0.027 & 0.030 & 0.034 & \best{0.021} & 0.027 \\
\midrule
\multirow{3}{=}{\textbf{JevAltBench}\\English, Turkish, German} & Accuracy (\up) & 88.8 & 91.4 & 93.6 & 93.8 & \best{95.2} \\
& Brier (\down) & 0.103 & 0.078 & 0.060 & 0.056 & \best{0.043} \\
& ECE (\down) & \best{0.024} & \best{0.024} & 0.036 & 0.032 & 0.041 \\
\bottomrule
\end{tabularx}
\end{table}

%% file: sections/app_cases.tex
\section{Mixed Requests and Failure Cases}
\label{app:cases}

\begin{VTbox}[unbreakable]{1. Mixed request to \code{POST /v1/decisions}}
\begin{lstlisting}[language={},basicstyle=\ttfamily\fontsize{9.5}{11.8}\selectfont]
{
  "model": "valen-27b",
  "input": [{"role": "user", "content": [
    {"type": "input_image", "image_url": "data:image/jpeg;base64,..."}
  ]}],
  "questions": [
    {"name": "kicker", "type": "bbox",
     "instructions": "guy kicking the ball"},
    {"name": "sport", "type": "choice",
     "instructions": "What sport is being played?",
     "choices": [
       {"value": "soccer", "description": "Association football"},
       {"value": "rugby",  "description": "Rugby football"}
     ]},
    {"name": "kicking", "type": "predicate",
     "instructions": "Someone is kicking a ball."},
    {"name": "energy", "type": "score",
     "instructions": "How energetic is the game?",
     "levels": [
       {"label": "Calm", "description": "Little movement"},
       {"label": "Active", "description": "Running and passing"},
       {"label": "Very intense", "description": "Fast contested play"}
     ]}
  ]
}
\end{lstlisting}
\vspace{4pt}
{\footnotesize Here \code{kicker} comes first, so all four questions share block~1 (\cref{fig:masks}e). Reordering questions can change direct visibility.}
\end{VTbox}

\begin{VTbox}[unbreakable]{2. Missing intent at 0.8B}
{\footnotesize Given tracking, refunds, and billing, the model routes an address change to tracking ($p=0.991$). Add \code{none} for review and ask separately whether the customer requests an address change.}
\end{VTbox}

\begin{VTbox}[unbreakable]{3. Wording and score uncertainty}
{\footnotesize Adding ``Hello support.'' or ``Thank you for your help.'' to a size-exchange request flips 0.8B from \code{none} to refunds. Include both variants in validation.\par
For fur fluffiness (\cref{fig:cases}b), 27B gives $[0.17,0.29,0.43,0.11]$ with confidence 0.26. Inspect the distribution before using its mean.}
\end{VTbox}

%% file: sections/app_system_card.tex
\section{Valen-Decision-1.5 System Card}
\label{app:system-card}

\begin{table}[htbp]
\caption{\textbf{Operating limits and intended use} for the five checkpoints in \cref{tab:configs}.}
\label{tab:system-card}
\vskip 0.06in
\tablestyle{4.4pt}{1.13}
\begin{tabularx}{\textwidth}{>{\raggedright\arraybackslash}p{3.1cm} >{\raggedright\arraybackslash}X}
\toprule
\rowcolor{vthead}
\textbf{Dimension} & \textbf{Specification \& Operational Guidance} \\
\midrule
Model family & Apache~2.0. Qwen3.5 at 0.8B, 2B, 4B, and 9B. Qwen3.8 at 27B. \\
\rowcolor{vtbggray!60}
Formats & Transformers, ONNX, and BF16 GGUF with \mask{bbox\_blocks}. \\
Inputs and outputs & Text, images, 16-frame clips. 16K context, training blocks up to 8,000 tokens and eight questions. Returns probabilities or boxes with confidence. \\
\rowcolor{vtbggray!60}
Intended use & Routing, moderation, scoring, rule execution, and visual localization. \\
Outside scope & Open-ended generation, unlisted intents, multi-step arithmetic, large question batches, and unverified irreversible actions. \\
\rowcolor{vtbggray!60}
Hosted demo & \code{/v1/decisions} and \code{/v1/systemone} allow one image. Image, question, candidate, and character limits trigger HTTP 400. Self-host for video or larger batches. \\
Escalation & Validate on realistic inputs. Refer \code{none} and low-confidence answers to a human or deliberative model (\cref{sec:mitigations}). \\
\bottomrule
\end{tabularx}
\end{table}
\begin{table}[htbp]
\caption{\textbf{Direct visibility under \mask{bbox\_blocks}.} $b$ is the effective block ID after remapping.}
\label{tab:compile-spans}
\vskip 0.06in
\tablestyle{4.5pt}{1.13}
\begin{tabularx}{\textwidth}{>{\raggedright\arraybackslash}l c >{\raggedright\arraybackslash}X >{\raggedright\arraybackslash}X}
\toprule
\rowcolor{vthead}
\textbf{Span} & \textbf{Block $b$} & \textbf{Contents} & \textbf{Visible Keys} \\
\midrule
Prefix & $-1$ & System and multimodal state & Prefix only \\
Glue & $0$ & Shared turn delimiters & Prefix and glue \\
Block 1 & $1$ & All non-box questions and any first-position box & Prefix, glue, and block 1 \\
Later box $i$ & $i>1$ & Schema $q_i$ and readout $r_i$ & Prefix, glue, and block $i$ \\
Padding & $-2$ & Batch alignment & Excluded as keys \\
\bottomrule
\end{tabularx}
\end{table}

\paragraph{Numerical checks before release.}
The dense mask matched both a token-level reference and the Transformers overlay exactly. Replacing all suffix questions left Qwen3.5 prefix hidden states unchanged, allowing repeated requests to reuse the same cached keys and values. Batched and individual requests agreed exactly with per-row boundaries. Attention gradients with and without checkpointing differed by at most 1.5\% in relative terms. Exported checkpoints also passed exact save-and-reload checks.

%% file: sections/app_related.tex
\section{Related Work}
\label{app:related}

\paragraph{Typed decisions.}
System One models \citep{typesafe2026jev} apply dual-process accounts of fast judgment \citep{kahneman2011thinking,evans2008dual} to caller-defined tasks. They draw on reranking \citep{nogueira2019passage,humeau2020poly}, entailment \citep{yin2019benchmarking}, cloze scoring \citep{schick2021exploiting,brown2020language}, reward models \citep{ouyang2022training,liu2025skywork,zang2025internlm}, safety classifiers \citep{inan2023llama,chi2024llama,zeng2025shieldgemma,zhao2025qwen3guard}, and generative judges \citep{zheng2023judging,chen2024mllm,zhang2025generative}.

\paragraph{Attention and grounding.}
Base Labs \citep{kirkby2026mammoth} applies block-bidirectional attention to decision models. Perplexity's Decider v1.1 also changes full attention while retaining native linear attention \citep{perplexity2026decider}. Our setup draws on vision-language modeling \citep{radford2021learning,liu2023visual,bai2025qwen25vl,yang2025qwen3}, prefix encoding \citep{raffel2020exploring,dong2019unified,beyer2024paligemma,behnamghader2024llm2vec}, batch prompting \citep{cheng2023batch}, and cache reuse \citep{kwon2023efficient,zheng2024sglang,juravsky2024hydragen}. Prior work decodes coordinates \citep{peng2023kosmos2,chen2023shikra,you2024ferret,cheng2024seeclick,wu2025osatlas,lin2025showui} or regresses boxes \citep{tian2019fcos,carion2020end,rezatofighi2019generalized,kamath2021mdetr,liu2024grounding}. Referring expressions \citep{kazemzadeh2014referitgame,yu2016modeling,mao2016generation} and GUI benchmarks such as ScreenSpot-Pro \citep{li2025screenspotpro} test complementary settings.

\paragraph{Evaluation.}
JevalKit adapts common evaluation harnesses \citep{liang2023holistic,duan2024vlmevalkit,zhang2024lmmseval,team2026roller} to decision distributions, combining proper scores \citep{brier1950verification,epstein1969scoring}, temperature scaling \citep{guo2017calibration}, and selective prediction \citep{geifman2017selective,hendrycks2017baseline}.

%% file: refs.bib
@misc{valen2026repo,
  author       = {{Valen Team}},
  title        = {{Valen-Decision}: A Multimodal System One Decision Model for Text, Images and Video},
  year         = {2026},
  howpublished = {\url{https://github.com/Valen-Team/Valen}},
  note         = {Version 0.4.0}
}

@misc{kirkby2026mammoth,
  author       = {Kirkby, Max and Psenka, Michael and Villeneuve, Thomas and Sharma, Aaryam and O'Neill, Charles},
  title        = {{Mammoth-1} and {Elephant-1}: Frontier Decision Models},
  year         = {2026},
  howpublished = {Base Labs, Technical Report 005, \url{https://labs.baseten.co/articles/mammoth-1-and-elephant-1-frontier-decision-models}}
}

@misc{perplexity2026decider,
  author       = {{Perplexity AI}},
  title        = {{Pplx-Decider-v1.1-27B}},
  year         = {2026},
  howpublished = {Model card, \url{https://huggingface.co/perplexity-ai/pplx-decider-v1.1-27b}}
}

@misc{typesafe2026jev,
  author       = {Almeida, Diogo},
  title        = {Introducing System One Models \& {Jev}},
  year         = {2026},
  howpublished = {TypeSafe blog, \url{https://typesafe.ai/blog/introducing-system-one-models-and-jev}}
}

@misc{decisionindex2026,
  author       = {{Decision Index maintainers}},
  title        = {{Decision Index}: Reproduction Kit and Public Leaderboard},
  year         = {2026},
  howpublished = {\url{https://github.com/apolinario/decision-index}},
  note         = {Text track 0.4.1, vision track 0.4}
}

@misc{jevalkit2026,
  author       = {{Valen Team}},
  title        = {{JevalKit}: Evaluation Toolkit for Decision Models},
  year         = {2026},
  howpublished = {\url{https://github.com/Valen-Team/JevalKit}}
}

@article{team2026roller,
  author       = {{Valen Team}},
  title        = {{Roller}: Agent Trajectory Collection Across Models and Harnesses},
  journal      = {arXiv preprint arXiv:2611.40591},
  year         = {2026}
}

@misc{vdb2026,
  author       = {{Valen Team}},
  title        = {{VisualDecisionBench}},
  year         = {2026},
  howpublished = {\url{https://huggingface.co/datasets/Valen-Team/VisualDecisionBench}}
}

@misc{qwen35,
  author       = {{Qwen Team}},
  title        = {{Qwen3.5}},
  year         = {2026},
  howpublished = {\url{https://huggingface.co/Qwen/Qwen3.5-2B}}
}

@misc{qwen38,
  author       = {{Qwen Team}},
  title        = {{Qwen3.8}},
  year         = {2026},
  howpublished = {\url{https://huggingface.co/Qwen}}
}

@misc{jevalkitspace2026,
  author       = {{Valen Team}},
  title        = {{JevalKit} Leaderboard},
  year         = {2026},
  howpublished = {\url{https://huggingface.co/spaces/Valen-Team/JevalKit-Leaderboard}}
}

@article{duan2024vlmevalkit,
  author  = {Duan, Haodong and Fang, Xinyu and Yang, Junming and Zhao, Xiangyu and Ma, Zerun and Qiao, Yuxuan and Li, Mo and Liang, Tianhao and Zhu, Lin and Agarwal, Amit and others},
  title   = {{VLMEvalKit}: An Open-Source Toolkit for Evaluating Large Multi-Modality Models},
  journal = {arXiv preprint arXiv:2407.11691},
  year    = {2024}
}

@article{zhang2024lmmseval,
  author  = {Zhang, Kaichen and Li, Bo and Zhang, Peiyuan and Pu, Fanyi and Cahyono, Joshua Adrian and Hu, Kairui and Liu, Shuai and Zhang, Yuanhan and Yang, Jingkang and Li, Chunyuan and Liu, Ziwei},
  title   = {{LMMs-Eval}: Reality Check on the Evaluation of Large Multimodal Models},
  journal = {arXiv preprint arXiv:2407.12772},
  year    = {2024}
}

@article{liang2023holistic,
  author  = {Liang, Percy and Bommasani, Rishi and Lee, Tony and Tsipras, Dimitris and Soylu, Dilara and Yasunaga, Michihiro and Zhang, Yian and Narayanan, Deepak and Wu, Yuhuai and Kumar, Ananya and others},
  title   = {Holistic Evaluation of Language Models},
  journal = {Transactions on Machine Learning Research},
  year    = {2023}
}

@book{kahneman2011thinking,
  author    = {Kahneman, Daniel},
  title     = {Thinking, Fast and Slow},
  publisher = {Farrar, Straus and Giroux},
  address   = {New York},
  year      = {2011}
}

@article{evans2008dual,
  author  = {Evans, Jonathan St. B. T.},
  title   = {Dual-Processing Accounts of Reasoning, Judgment, and Social Cognition},
  journal = {Annual Review of Psychology},
  volume  = {59},
  pages   = {255--278},
  year    = {2008}
}

@inproceedings{ouyang2022training,
  author    = {Ouyang, Long and Wu, Jeffrey and Jiang, Xu and Almeida, Diogo and Wainwright, Carroll and Mishkin, Pamela and Zhang, Chong and Agarwal, Sandhini and Slama, Katarina and Ray, Alex and others},
  title     = {Training Language Models to Follow Instructions with Human Feedback},
  booktitle = {Advances in Neural Information Processing Systems},
  year      = {2022}
}

@inproceedings{zheng2023judging,
  author    = {Zheng, Lianmin and Chiang, Wei-Lin and Sheng, Ying and Zhuang, Siyuan and Wu, Zhanghao and Zhuang, Yonghao and Lin, Zi and Li, Zhuohan and Li, Dacheng and Xing, Eric P. and Zhang, Hao and Gonzalez, Joseph E. and Stoica, Ion},
  title     = {Judging {LLM}-as-a-Judge with {MT-Bench} and {Chatbot Arena}},
  booktitle = {Advances in Neural Information Processing Systems, Datasets and Benchmarks Track},
  year      = {2023}
}

@article{nogueira2019passage,
  author  = {Nogueira, Rodrigo and Cho, Kyunghyun},
  title   = {Passage Re-ranking with {BERT}},
  journal = {arXiv preprint arXiv:1901.04085},
  year    = {2019}
}

@inproceedings{humeau2020poly,
  author    = {Shuster, Kurt and Humeau, Samuel and Lachaux, Marie-Anne and Weston, Jason},
  title     = {Poly-encoders: Transformer Architectures and Pre-training Strategies for Fast and Accurate Multi-sentence Scoring},
  booktitle = {International Conference on Learning Representations},
  year      = {2020}
}

@inproceedings{yin2019benchmarking,
  author    = {Yin, Wenpeng and Hay, Jamaal and Roth, Dan},
  title     = {Benchmarking Zero-shot Text Classification: Datasets, Evaluation and Entailment Approach},
  booktitle = {Proceedings of the 2019 Conference on Empirical Methods in Natural Language Processing and the 9th International Joint Conference on Natural Language Processing},
  pages     = {3914--3923},
  year      = {2019}
}

@inproceedings{schick2021exploiting,
  author    = {Schick, Timo and Sch{\"u}tze, Hinrich},
  title     = {Exploiting Cloze-Questions for Few-Shot Text Classification and Natural Language Inference},
  booktitle = {Proceedings of the 16th Conference of the European Chapter of the Association for Computational Linguistics: Main Volume},
  pages     = {255--269},
  year      = {2021}
}

@inproceedings{brown2020language,
  author    = {Brown, Tom and Mann, Benjamin and Ryder, Nick and Subbiah, Melanie and Kaplan, Jared D. and Dhariwal, Prafulla and Neelakantan, Arvind and Shyam, Pranav and Sastry, Girish and Askell, Amanda and others},
  title     = {Language Models are Few-Shot Learners},
  booktitle = {Advances in Neural Information Processing Systems},
  year      = {2020}
}

@inproceedings{pezeshkpour2024large,
  author    = {Pezeshkpour, Pouya and Hruschka, Estevam},
  title     = {Large Language Models Sensitivity to The Order of Options in Multiple-Choice Questions},
  booktitle = {Findings of the Association for Computational Linguistics: NAACL 2024},
  pages     = {2006--2017},
  year      = {2024}
}

@inproceedings{radford2021learning,
  author    = {Radford, Alec and Kim, Jong Wook and Hallacy, Chris and Ramesh, Aditya and Goh, Gabriel and Agarwal, Sandhini and Sastry, Girish and Askell, Amanda and Mishkin, Pamela and Clark, Jack and Krueger, Gretchen and Sutskever, Ilya},
  title     = {Learning Transferable Visual Models From Natural Language Supervision},
  booktitle = {Proceedings of the 38th International Conference on Machine Learning},
  pages     = {8748--8763},
  year      = {2021}
}

@inproceedings{liu2023visual,
  author    = {Liu, Haotian and Li, Chunyuan and Wu, Qingyang and Lee, Yong Jae},
  title     = {Visual Instruction Tuning},
  booktitle = {Advances in Neural Information Processing Systems},
  year      = {2023}
}

@article{bai2025qwen25vl,
  author  = {Bai, Shuai and Chen, Keqin and Liu, Xuejing and Wang, Jialin and Ge, Wenbin and Song, Sibo and Dang, Kai and Wang, Peng and Wang, Shijie and Tang, Jun and others},
  title   = {{Qwen2.5-VL} Technical Report},
  journal = {arXiv preprint arXiv:2502.13923},
  year    = {2025}
}

@article{yang2025qwen3,
  author  = {Yang, An and Li, Anfeng and Yang, Baosong and Zhang, Beichen and Hui, Binyuan and Zheng, Bo and Yu, Bowen and Gao, Chang and Huang, Chengen and Lv, Chenxu and others},
  title   = {{Qwen3} Technical Report},
  journal = {arXiv preprint arXiv:2505.09388},
  year    = {2025}
}

@article{beyer2024paligemma,
  author  = {Beyer, Lucas and Steiner, Andreas and Pinto, Andr{\'e} Susano and Kolesnikov, Alexander and Wang, Xiao and Salz, Daniel and Neumann, Maxim and Alabdulmohsin, Ibrahim and Tschannen, Michael and Bugliarello, Emanuele and others},
  title   = {{PaliGemma}: A Versatile {3B} {VLM} for Transfer},
  journal = {arXiv preprint arXiv:2407.07726},
  year    = {2024}
}

@article{raffel2020exploring,
  author  = {Raffel, Colin and Shazeer, Noam and Roberts, Adam and Lee, Katherine and Narang, Sharan and Matena, Michael and Zhou, Yanqi and Li, Wei and Liu, Peter J.},
  title   = {Exploring the Limits of Transfer Learning with a Unified Text-to-Text Transformer},
  journal = {Journal of Machine Learning Research},
  volume  = {21},
  number  = {140},
  pages   = {1--67},
  year    = {2020}
}

@inproceedings{dong2019unified,
  author    = {Dong, Li and Yang, Nan and Wang, Wenhui and Wei, Furu and Liu, Xiaodong and Wang, Yu and Gao, Jianfeng and Zhou, Ming and Hon, Hsiao-Wuen},
  title     = {Unified Language Model Pre-training for Natural Language Understanding and Generation},
  booktitle = {Advances in Neural Information Processing Systems},
  year      = {2019}
}

@inproceedings{behnamghader2024llm2vec,
  author    = {BehnamGhader, Parishad and Adlakha, Vaibhav and Mosbach, Marius and Bahdanau, Dzmitry and Chapados, Nicolas and Reddy, Siva},
  title     = {{LLM2Vec}: Large Language Models Are Secretly Powerful Text Encoders},
  booktitle = {Conference on Language Modeling},
  year      = {2024}
}

@inproceedings{yang2025gated,
  author    = {Yang, Songlin and Kautz, Jan and Hatamizadeh, Ali},
  title     = {Gated Delta Networks: Improving {Mamba2} with Delta Rule},
  booktitle = {International Conference on Learning Representations},
  year      = {2025}
}

@inproceedings{tolstikhin2021mlp,
  author    = {Tolstikhin, Ilya O. and Houlsby, Neil and Kolesnikov, Alexander and Beyer, Lucas and Zhai, Xiaohua and Unterthiner, Thomas and Yung, Jessica and Steiner, Andreas and Keysers, Daniel and Uszkoreit, Jakob and Lucic, Mario and Dosovitskiy, Alexey},
  title     = {{MLP-Mixer}: An all-{MLP} Architecture for Vision},
  booktitle = {Advances in Neural Information Processing Systems},
  year      = {2021}
}

@article{zhao2023pytorch,
  author  = {Zhao, Yanli and Gu, Andrew and Varma, Rohan and Luo, Liang and Huang, Chien-Chin and Xu, Min and Wright, Less and Shojanazeri, Hamid and Ott, Myle and Shleifer, Sam and Desmaison, Alban and Balioglu, Can and Damania, Pritam and Nguyen, Bernard and Chauhan, Geeta and Hao, Yuchen and Mathews, Ajit and Li, Shen},
  title   = {{PyTorch FSDP}: Experiences on Scaling Fully Sharded Data Parallel},
  journal = {Proceedings of the VLDB Endowment},
  volume  = {16},
  number  = {12},
  pages   = {3848--3860},
  year    = {2023}
}

@inproceedings{kwon2023efficient,
  author    = {Kwon, Woosuk and Li, Zhuohan and Zhuang, Siyuan and Sheng, Ying and Zheng, Lianmin and Yu, Cody Hao and Gonzalez, Joseph and Zhang, Hao and Stoica, Ion},
  title     = {Efficient Memory Management for Large Language Model Serving with {PagedAttention}},
  booktitle = {Proceedings of the 29th Symposium on Operating Systems Principles},
  pages     = {611--626},
  year      = {2023}
}

@inproceedings{zheng2024sglang,
  author    = {Zheng, Lianmin and Yin, Liangsheng and Xie, Zhiqiang and Sun, Chuyue and Huang, Jeff and Yu, Cody Hao and Cao, Shiyi and Kozyrakis, Christos and Stoica, Ion and Gonzalez, Joseph E. and Barrett, Clark and Sheng, Ying},
  title     = {{SGLang}: Efficient Execution of Structured Language Model Programs},
  booktitle = {Advances in Neural Information Processing Systems},
  year      = {2024}
}

@article{juravsky2024hydragen,
  author  = {Juravsky, Jordan and Brown, Bradley and Ehrlich, Ryan and Fu, Daniel Y. and R{\'e}, Christopher and Mirhoseini, Azalia},
  title   = {Hydragen: High-Throughput {LLM} Inference with Shared Prefixes},
  journal = {arXiv preprint arXiv:2402.05099},
  year    = {2024}
}

@inproceedings{cheng2023batch,
  author    = {Cheng, Zhoujun and Kasai, Jungo and Yu, Tao},
  title     = {Batch Prompting: Efficient Inference with Large Language Model {APIs}},
  booktitle = {Proceedings of the 2023 Conference on Empirical Methods in Natural Language Processing: Industry Track},
  pages     = {792--810},
  year      = {2023}
}

@inproceedings{tian2019fcos,
  author    = {Tian, Zhi and Shen, Chunhua and Chen, Hao and He, Tong},
  title     = {{FCOS}: Fully Convolutional One-Stage Object Detection},
  booktitle = {Proceedings of the IEEE/CVF International Conference on Computer Vision},
  pages     = {9627--9636},
  year      = {2019}
}

@inproceedings{rezatofighi2019generalized,
  author    = {Rezatofighi, Hamid and Tsoi, Nathan and Gwak, JunYoung and Sadeghian, Amir and Reid, Ian and Savarese, Silvio},
  title     = {Generalized Intersection over Union: A Metric and a Loss for Bounding Box Regression},
  booktitle = {Proceedings of the IEEE/CVF Conference on Computer Vision and Pattern Recognition},
  pages     = {658--666},
  year      = {2019}
}

@inproceedings{carion2020end,
  author    = {Carion, Nicolas and Massa, Francisco and Synnaeve, Gabriel and Usunier, Nicolas and Kirillov, Alexander and Zagoruyko, Sergey},
  title     = {End-to-End Object Detection with Transformers},
  booktitle = {European Conference on Computer Vision},
  pages     = {213--229},
  year      = {2020}
}

@inproceedings{kamath2021mdetr,
  author    = {Kamath, Aishwarya and Singh, Mannat and LeCun, Yann and Synnaeve, Gabriel and Misra, Ishan and Carion, Nicolas},
  title     = {{MDETR}: Modulated Detection for End-to-End Multi-Modal Understanding},
  booktitle = {Proceedings of the IEEE/CVF International Conference on Computer Vision},
  pages     = {1780--1790},
  year      = {2021}
}

@inproceedings{liu2024grounding,
  author    = {Liu, Shilong and Zeng, Zhaoyang and Ren, Tianhe and Li, Feng and Zhang, Hao and Yang, Jie and Jiang, Qing and Li, Chunyuan and Yang, Jianwei and Su, Hang and Zhu, Jun and Zhang, Lei},
  title     = {Grounding {DINO}: Marrying {DINO} with Grounded Pre-Training for Open-Set Object Detection},
  booktitle = {European Conference on Computer Vision},
  pages     = {38--55},
  year      = {2024}
}

@inproceedings{peng2023kosmos2,
  author    = {Peng, Zhiliang and Wang, Wenhui and Dong, Li and Hao, Yaru and Huang, Shaohan and Ma, Shuming and Ye, Qixiang and Wei, Furu},
  title     = {Kosmos-2: Grounding Multimodal Large Language Models to the World},
  booktitle = {International Conference on Learning Representations},
  year      = {2024}
}

@article{chen2023shikra,
  author  = {Chen, Keqin and Zhang, Zhao and Zeng, Weili and Zhang, Richong and Zhu, Feng and Zhao, Rui},
  title   = {Shikra: Unleashing Multimodal {LLM}'s Referential Dialogue Magic},
  journal = {arXiv preprint arXiv:2306.15195},
  year    = {2023}
}

@inproceedings{you2024ferret,
  author    = {You, Haoxuan and Zhang, Haotian and Gan, Zhe and Du, Xianzhi and Zhang, Bowen and Wang, Zirui and Cao, Liangliang and Chang, Shih-Fu and Yang, Yinfei},
  title     = {Ferret: Refer and Ground Anything Anywhere at Any Granularity},
  booktitle = {International Conference on Learning Representations},
  year      = {2024}
}

@inproceedings{kazemzadeh2014referitgame,
  author    = {Kazemzadeh, Sahar and Ordonez, Vicente and Matten, Mark and Berg, Tamara},
  title     = {{ReferItGame}: Referring to Objects in Photographs of Natural Scenes},
  booktitle = {Proceedings of the 2014 Conference on Empirical Methods in Natural Language Processing},
  pages     = {787--798},
  year      = {2014}
}

@inproceedings{yu2016modeling,
  author    = {Yu, Licheng and Poirson, Patrick and Yang, Shan and Berg, Alexander C. and Berg, Tamara L.},
  title     = {Modeling Context in Referring Expressions},
  booktitle = {European Conference on Computer Vision},
  pages     = {69--85},
  year      = {2016}
}

@inproceedings{mao2016generation,
  author    = {Mao, Junhua and Huang, Jonathan and Toshev, Alexander and Camburu, Oana and Yuille, Alan L. and Murphy, Kevin},
  title     = {Generation and Comprehension of Unambiguous Object Descriptions},
  booktitle = {Proceedings of the IEEE Conference on Computer Vision and Pattern Recognition},
  pages     = {11--20},
  year      = {2016}
}

@inproceedings{lin2014microsoft,
  author    = {Lin, Tsung-Yi and Maire, Michael and Belongie, Serge and Hays, James and Perona, Pietro and Ramanan, Deva and Doll{\'a}r, Piotr and Zitnick, C. Lawrence},
  title     = {{Microsoft COCO}: Common Objects in Context},
  booktitle = {European Conference on Computer Vision},
  pages     = {740--755},
  year      = {2014}
}

@inproceedings{cheng2024seeclick,
  author    = {Cheng, Kanzhi and Sun, Qiushi and Chu, Yougang and Xu, Fangzhi and Li, Yantao and Zhang, Jianbing and Wu, Zhiyong},
  title     = {{SeeClick}: Harnessing {GUI} Grounding for Advanced Visual {GUI} Agents},
  booktitle = {Proceedings of the 62nd Annual Meeting of the Association for Computational Linguistics},
  pages     = {9313--9332},
  year      = {2024}
}

@inproceedings{li2025screenspotpro,
  author    = {Li, Kaixin and Meng, Ziyang and Lin, Hongzhan and Luo, Ziyang and Tian, Yuchen and Ma, Jing and Huang, Zhiyong and Chua, Tat-Seng},
  title     = {{ScreenSpot-Pro}: {GUI} Grounding for Professional High-Resolution Computer Use},
  booktitle = {Proceedings of the 33rd ACM International Conference on Multimedia},
  pages     = {8778--8786},
  year      = {2025}
}

@inproceedings{deng2023mind2web,
  author    = {Deng, Xiang and Gu, Yu and Zheng, Boyuan and Chen, Shijie and Stevens, Samuel and Wang, Boshi and Sun, Huan and Su, Yu},
  title     = {{Mind2Web}: Towards a Generalist Agent for the Web},
  booktitle = {Advances in Neural Information Processing Systems, Datasets and Benchmarks Track},
  year      = {2023}
}

@inproceedings{wu2025osatlas,
  author    = {Wu, Zhiyong and Wu, Zhenyu and Xu, Fangzhi and Wang, Yian and Sun, Qiushi and Jia, Chengyou and Cheng, Kanzhi and Ding, Zichen and Chen, Liheng and Liang, Paul Pu and Qiao, Yu},
  title     = {{OS-ATLAS}: Foundation Action Model for Generalist {GUI} Agents},
  booktitle = {International Conference on Learning Representations},
  year      = {2025}
}

@inproceedings{lin2025showui,
  author    = {Lin, Kevin Qinghong and Li, Linjie and Gao, Difei and Yang, Zhengyuan and Wu, Shiwei and Bai, Zechen and Lei, Stan Weixian and Wang, Lijuan and Shou, Mike Zheng},
  title     = {{ShowUI}: One Vision-Language-Action Model for {GUI} Visual Agent},
  booktitle = {Proceedings of the IEEE/CVF Conference on Computer Vision and Pattern Recognition},
  pages     = {19498--19508},
  year      = {2025}
}

@inproceedings{casanueva2020efficient,
  author    = {Casanueva, I{\~n}igo and Tem{\v{c}}inas, Tadas and Gerz, Daniela and Henderson, Matthew and Vuli{\'c}, Ivan},
  title     = {Efficient Intent Detection with Dual Sentence Encoders},
  booktitle = {Proceedings of the 2nd Workshop on Natural Language Processing for Conversational AI},
  pages     = {38--45},
  year      = {2020}
}

@inproceedings{guo2017calibration,
  author    = {Guo, Chuan and Pleiss, Geoff and Sun, Yu and Weinberger, Kilian Q.},
  title     = {On Calibration of Modern Neural Networks},
  booktitle = {Proceedings of the 34th International Conference on Machine Learning},
  pages     = {1321--1330},
  year      = {2017}
}

@article{brier1950verification,
  author  = {Brier, Glenn W.},
  title   = {Verification of Forecasts Expressed in Terms of Probability},
  journal = {Monthly Weather Review},
  volume  = {78},
  number  = {1},
  pages   = {1--3},
  year    = {1950}
}

@article{epstein1969scoring,
  author  = {Epstein, Edward S.},
  title   = {A Scoring System for Probability Forecasts of Ranked Categories},
  journal = {Journal of Applied Meteorology},
  volume  = {8},
  number  = {6},
  pages   = {985--987},
  year    = {1969}
}

@inproceedings{geifman2017selective,
  author    = {Geifman, Yonatan and El-Yaniv, Ran},
  title     = {Selective Classification for Deep Neural Networks},
  booktitle = {Advances in Neural Information Processing Systems},
  year      = {2017}
}

@inproceedings{hendrycks2017baseline,
  author    = {Hendrycks, Dan and Gimpel, Kevin},
  title     = {A Baseline for Detecting Misclassified and Out-of-Distribution Examples in Neural Networks},
  booktitle = {International Conference on Learning Representations},
  year      = {2017}
}

@article{mcnemar1947note,
  author  = {McNemar, Quinn},
  title   = {Note on the Sampling Error of the Difference Between Correlated Proportions or Percentages},
  journal = {Psychometrika},
  volume  = {12},
  number  = {2},
  pages   = {153--157},
  year    = {1947}
}

@inproceedings{wang2024large,
  author    = {Wang, Peiyi and Li, Lei and Chen, Liang and Cai, Zefan and Zhu, Dawei and Lin, Binghuai and Cao, Yunbo and Kong, Lingpeng and Liu, Qi and Liu, Tianyu and Sui, Zhifang},
  title     = {Large Language Models are not Fair Evaluators},
  booktitle = {Proceedings of the 62nd Annual Meeting of the Association for Computational Linguistics},
  year      = {2024}
}

@inproceedings{chen2024mllm,
  author    = {Chen, Dongping and Chen, Ruoxi and Zhang, Shilin and others},
  title     = {{MLLM}-as-a-Judge: Assessing Multimodal {LLM}-as-a-Judge with Vision-Language Benchmark},
  booktitle = {International Conference on Machine Learning},
  year      = {2024}
}

@inproceedings{li2025vlrewardbench,
  author    = {Li, Lei and Wei, Yuancheng and Xie, Zhihui and Yang, Xuqing and Song, Yifan and Wang, Peiyi and An, Chenxin and Liu, Tianyu and Li, Sujian and Lin, Bill Yuchen and Kong, Lingpeng and Liu, Qi},
  title     = {{VL-RewardBench}: A Challenging Benchmark for Vision-Language Generative Reward Models},
  booktitle = {IEEE/CVF Conference on Computer Vision and Pattern Recognition},
  year      = {2025}
}

@article{openai2023gpt4,
  author  = {{OpenAI}},
  title   = {{GPT-4} Technical Report},
  journal = {arXiv preprint arXiv:2303.08774},
  year    = {2023}
}

@inproceedings{tian2023just,
  author    = {Tian, Katherine and Mitchell, Eric and Zhou, Allan and others},
  title     = {Just Ask for Calibration: Strategies for Eliciting Calibrated Confidence Scores from Language Models Fine-Tuned with Human Feedback},
  booktitle = {Conference on Empirical Methods in Natural Language Processing},
  year      = {2023}
}

@inproceedings{xiong2024can,
  author    = {Xiong, Miao and Hu, Zhiyuan and Lu, Xinyang and others},
  title     = {Can {LLMs} Express Their Uncertainty? An Empirical Evaluation of Confidence Elicitation in {LLMs}},
  booktitle = {International Conference on Learning Representations},
  year      = {2024}
}

@inproceedings{liu2025skywork,
  author    = {Liu, Chris Yuhao and Zeng, Liang and Xiao, Yuzhen and others},
  title     = {{Skywork-Reward-V2}: Scaling Preference Data Curation via Human-{AI} Synergy},
  booktitle = {International Conference on Learning Representations},
  year      = {2026}
}

@inproceedings{zang2025internlm,
  author    = {Zang, Yuhang and Dong, Xiaoyi and Zhang, Pan and others},
  title     = {{InternLM-XComposer2.5-Reward}: A Simple Yet Effective Multi-Modal Reward Model},
  booktitle = {Findings of the Association for Computational Linguistics: ACL 2025},
  year      = {2025}
}

@article{inan2023llama,
  author  = {Inan, Hakan and Upasani, Kartikeya and Chi, Jianfeng and others},
  title   = {{Llama Guard}: {LLM}-based Input-Output Safeguard for Human-{AI} Conversations},
  journal = {arXiv preprint arXiv:2312.06674},
  year    = {2023}
}

@article{chi2024llama,
  author  = {Chi, Jianfeng and Karn, Ujjwal and Zhan, Hongyuan and others},
  title   = {{Llama Guard 3 Vision}: Safeguarding Human-{AI} Image Understanding Conversations},
  journal = {arXiv preprint arXiv:2411.10414},
  year    = {2024}
}

@article{zeng2025shieldgemma,
  author  = {Zeng, Wenjun and Kurniawan, Dana and Mullins, Ryan and others},
  title   = {{ShieldGemma 2}: Robust and Tractable Image Content Moderation},
  journal = {arXiv preprint arXiv:2504.01081},
  year    = {2025}
}

@article{zhao2025qwen3guard,
  author  = {Zhao, Haiquan and Yuan, Chenhan and Huang, Fei and others},
  title   = {{Qwen3Guard} Technical Report},
  journal = {arXiv preprint arXiv:2510.14276},
  year    = {2025}
}

@article{zhang2025qwen3,
  author  = {Zhang, Yanzhao and Li, Mingxin and Long, Dingkun and others},
  title   = {{Qwen3 Embedding}: Advancing Text Embedding and Reranking Through Foundation Models},
  journal = {arXiv preprint arXiv:2506.05176},
  year    = {2025}
}

@inproceedings{zhang2025generative,
  author    = {Zhang, Lunjun and Hosseini, Arian and Bansal, Hritik and others},
  title     = {Generative Verifiers: Reward Modeling as Next-Token Prediction},
  booktitle = {International Conference on Learning Representations},
  year      = {2025}
}
